\documentclass[letterpaper]{article} 
\usepackage[ccby]{aaai2027}  
\usepackage[hyphens]{url}  
\usepackage{graphicx} 
\usepackage{natbib}  
\usepackage{caption} 
\usepackage{algorithm}
\usepackage{algorithmic}
\usepackage{multirow}
\usepackage{amsthm}
\usepackage{graphicx}
\usepackage{subcaption}
\usepackage{booktabs}
\newtheorem{theorem}{Theorem}
\usepackage{newfloat}
\usepackage{listings}
\DeclareCaptionStyle{ruled}{labelfont=normalfont,labelsep=colon,strut=off} 
\floatstyle{ruled}
\newfloat{listing}{tb}{lst}{}
\floatname{listing}{Listing}

\usepackage{booktabs}
\usepackage{amsmath}
\usepackage{amssymb}
\usepackage{amsthm}
\usepackage{amsfonts}
\usepackage{graphicx}
\usepackage{pgfplots}
\pgfplotsset{compat=1.18}
\usepackage{tikz}
\usetikzlibrary{positioning}
\newtheorem{definition}{Definition}

\title{DGTE: Depth-Aware Geometry Learning for  \\  Self-Supervised Taxonomy Expansion}

\author{
    Pankaj\textsuperscript{\rm 1},
    Parth Malik\textsuperscript{\rm 1},
    Dhruv Kumar\textsuperscript{\rm 2},
    Vikram Goyal\textsuperscript{\rm 1}
}

\affiliations{
    \textsuperscript{\rm 1}Indraprastha Institute of Information
    Technology Delhi, New Delhi, India\\
    \textsuperscript{\rm 2}Birla Institute of Technology and Science, Pilani, Rajasthan, India\\
    \{pankaji, parth24405\}@iiitd.ac.in,
    dhruv.kumar@pilani.bits-pilani.ac.in,
    vikram@iiitd.ac.in
}

\begin{document}

\maketitle

\begin{abstract}
The taxonomy expansion task aims to automatically integrate new concepts into an existing seed taxonomy by identifying their most appropriate parent concepts. Existing methods primarily rank candidate parents using semantic similarity learned from concept representations. Although recent geometric approaches better capture semantic uncertainty and model hierarchical relations through their geometric representations, they do not explicitly learn the relative hierarchical depth between concepts or incorporate it directly into the parent-child compatibility score. To address this limitation, we propose \textbf{DGTE}, a depth-aware geometric taxonomy expansion framework that introduces a learnable hierarchical depth head to transform semantic compatibility into an explicit parent-child compatibility score. We instantiate DGTE in two complementary geometric spaces: \textbf{DGTE-Hyperbolic}, which learns adaptive hyperbolic cone geometry together with hierarchical depth, and \textbf{DGTE-Quantum}, which combines quantum fidelity with the proposed depth head to jointly model semantic similarity and hierarchical structure. Extensive experiments on five benchmark datasets demonstrate the effectiveness of DGTE. In particular, DGTE-Quantum improves average Accuracy over the best quantum and Gaussian baselines by \textbf{32.63\%} and \textbf{31.18\%}, respectively.

{\large\textbf{Code:}} \url{https://github.com/parthmlkiiit/-Depth-Aware-Geometry-Learning}.
\end{abstract}


\section{Introduction}

\begin{figure}[!t]
    \centering
    \includegraphics[scale=0.07]
    {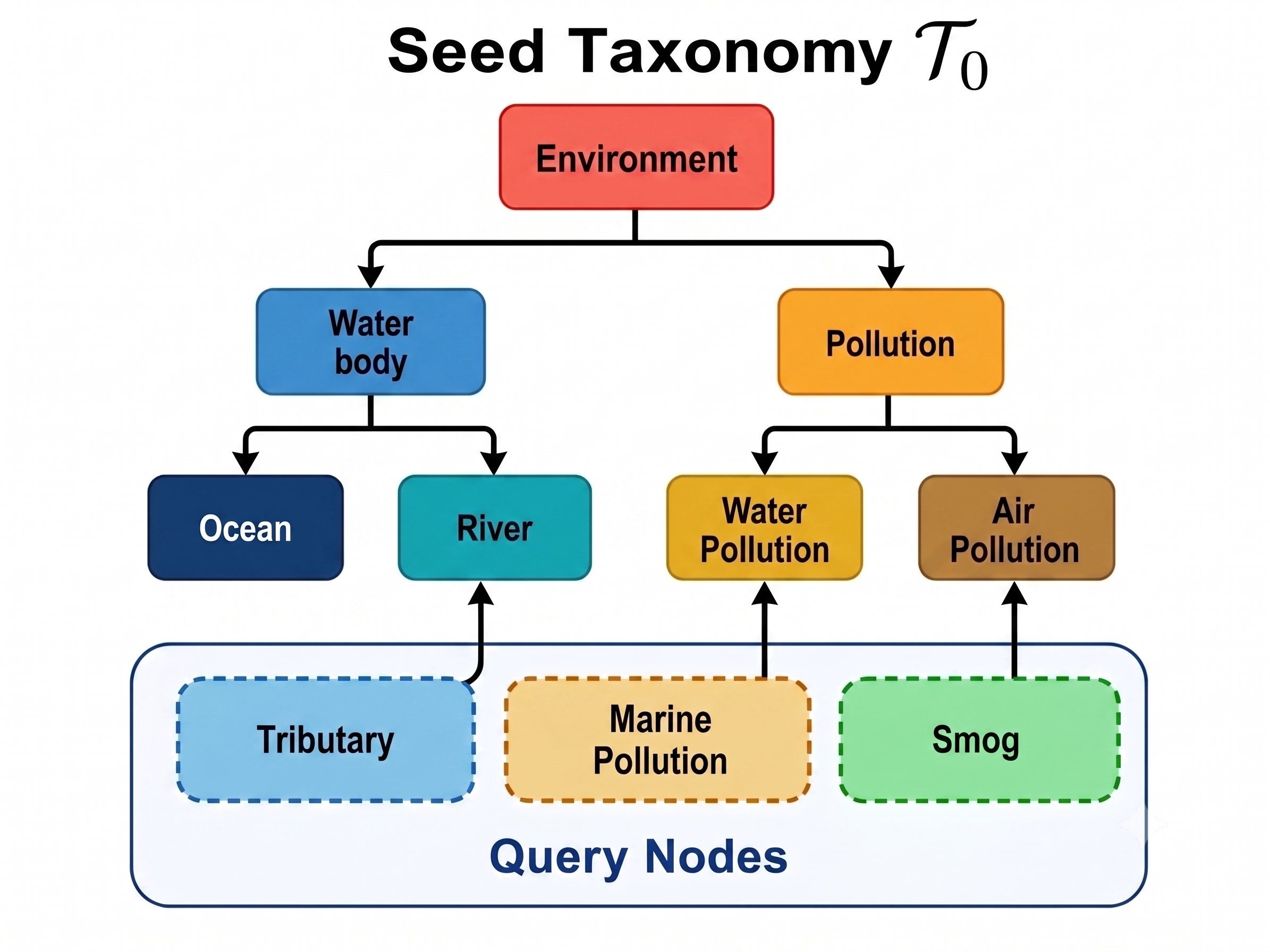}
    \caption{Illustration of taxonomy expansion, where query concepts \textbf{Tributary}, \textbf{Marine Pollution}, and \textbf{Smog} are inserted into the seed taxonomy at their most suitable parent positions.}
    \label{fig:taxonomy_expansion_teaser}
\end{figure}

A taxonomy organizes concepts through \emph{hypernymy} (``is-a'') relations and serves as a backbone for semantic search, e-commerce product search and recommendation, web content tagging, and content recommendation on large-scale platforms such as Amazon, Alibaba, and Pinterest \cite{10.1145/1031171.1031252,10.1145/3292500.3330727,2021ITKDE..33.2505P,10.1145/1772690.1772792,Mao_2020,karamanolakis-etal-2020-txtract,inbook,10.1145/3366423.3380271}. Building such taxonomies by hand requires substantial domain expertise and continuous maintenance, which becomes impractical as new concepts keep emerging. Early work induced taxonomies directly from corpora using graph pruning, topic modeling, and hierarchical clustering \cite{journals/coling/VelardiFN13,10.1145/3394486.3403244,10.1145/3219819.3220115}, but these methods typically need to rebuild the taxonomy when new concepts appear. This has led to \emph{automatic taxonomy expansion}, where the goal is to attach each new query concept $\mathbf{q}$ to its most suitable parent $\mathbf{p}$ in an existing seed taxonomy. Figure~\ref{fig:taxonomy_expansion_teaser} illustrates the task, where \textbf{Tributary} should be attached under \textbf{River}.


Recent taxonomy expansion methods increasingly combine semantic and structural signals. QuanTaxo \cite{mishra2026quantaxo} represents concepts as quantum density states, while TaxoBell \cite{mishra2026taxobell} uses multivariate Gaussians to model uncertainty. BoxTaxo \cite{ijcai2024p934} represents concepts as hyperrectangles with asymmetric intersection. Earlier methods include TEMP \cite{liu-etal-2021-temp}, which uses root-to-leaf paths as contextual supervision, and TaxoExpan \cite{10.1145/3366423.3380132}, which constructs ego-networks around candidate parents. Although these methods improve taxonomy expansion, they do not explicitly model relative concept depth within the compatibility score. Consequently, parent selection is inferred primarily from semantic and structural proximity rather than guided by an explicit hierarchical depth-aware signal.

To address this limitation, we propose \textbf{DGTE}, a depth-aware geometric taxonomy expansion framework that introduces a learnable hierarchical depth head to transform semantic compatibility into an asymmetric parent--child compatibility score. We instantiate DGTE in two complementary geometric spaces and study each independently. However, our approach is motivated by the success of hyperbolic geometry for hierarchical representation learning \cite{ma2021hyperexpantaxonomyexpansionhyperbolic,ganea2018hyperbolicentailmentconeslearning}. But \textbf{DGTE-Hyperbolic} learns entailment cone geometry directly from data rather than deriving the cone axis and aperture analytically, jointly optimizing hyperbolic proximity, curvature-aware directional consistency, cone containment, and hierarchical depth ordering. The \textbf{DGTE-Quantum} combines quantum fidelity with the proposed depth head to jointly model semantic compatibility and hierarchical directionality, converting a symmetric similarity measure into a hierarchy-aware compatibility score. Explicitly learning hierarchical depth during model training substantially improves taxonomy expansion performance in both geometric spaces.

The main contributions are summarized as follows:
\begin{itemize}
\item We propose \textbf{DGTE}, a depth-aware taxonomy expansion framework whose central component is a learnable hierarchical depth head that converts semantic compatibility into an asymmetric parent-child score. We instantiate the framework in hyperbolic and quantum space and evaluate each variant independently.

\item We introduce \textbf{DGTE-Hyperbolic}, a learnable hyperbolic cone model that jointly captures hyperbolic proximity, curvature-aware directional consistency, cone containment, and hierarchical depth ordering, enabling the cone geometry to be learned directly from data.

\item We introduce \textbf{DGTE-Quantum}, which transforms quantum fidelity from a symmetric semantic similarity measure into an asymmetric parent--child compatibility score through the learned hierarchical depth head.

\item Experiments on five benchmark datasets show that DGTE achieves strong performance across settings. Averaged over all datasets, DGTE-Quantum improves Accuracy, MRR, and Wu\&P over the SOTA baseline by \textbf{32.63\%}, \textbf{18.94\%}, and \textbf{12.20\%}, respectively, while DGTE-Hyperbolic achieves corresponding improvements of \textbf{22.52\%}, \textbf{13.17\%}, and \textbf{11.47\%}. 
\end{itemize}

\section{Related Work}

Existing methods can be broadly categorized into corpus-driven, self-supervised, and geometric representation learning approaches. Corpus-driven methods \cite{10.1145/3485447.3512002,10.1145/3394486.3403244,10.1145/3219819.3220115} utilize a seed taxonomy together with an external corpus to discover new concepts and predict hypernym links through relation classification. Although effective for expanding taxonomies, these methods rely heavily on corpus statistics and exhibit limited awareness of the global hierarchical structure. More recent self-supervised approaches \cite{10.1145/3485447.3511935,10.1145/3366423.3380132,liu-etal-2021-temp,takeoka-etal-2021-low} learn directly from the seed taxonomy by exploiting structural contexts such as ego-networks and root-to-leaf taxonomy paths. These methods significantly improve hierarchical representation learning by incorporating both local and global structural information. However, they still represent concepts as point embeddings and primarily optimize semantic similarity, making it difficult to explicitly capture the asymmetric nature of parent--child relationships and the hierarchical depth ordering inherent in taxonomies.

Recent studies have therefore explored geometric representations for hierarchical modeling. Box-based approaches \cite{ijcai2024p934,xue-etal-2024-insert} model hypernymy through asymmetric containment and overlap, while TaxoBell \cite{mishra2026taxobell} uses multivariate Gaussian distributions to capture semantic uncertainty. QuanTaxo \cite{mishra2026quantaxo} represents concepts as quantum density states and measures parent-child compatibility using quantum similarity. However, these methods still rely mainly on similarity or overlap and do not explicitly learn the relative depth between parent and child concepts or incorporate it directly into the compatibility score.

DGTE addresses this limitation by separating semantic compatibility from hierarchical directionality through learnable, geometry-agnostic depth term. Instead of relying on a symmetric similarity score alone, DGTE predicts an explicit depth value for each concept and incorporates the parent-child depth difference into the compatibility function. In hyperbolic space, it also learns the cone axis, aperture, and curvature from data rather than fixing them analytically, allowing the cone geometry to adapt to taxonomy structure. same learnable depth term is used in both hyperbolic and quantum spaces without changing underlying representations.

\section{Preliminaries}

\subsection{Quantum States and Fidelity}
\label{sec:quantum_prelim}

Unlike a point embedding, which places a concept at a single location, a quantum
state represents a concept as a probability distribution over latent semantic
components and can therefore encode several senses at once. Let
$L\in\mathbb{R}^{d\times r}$ be a rank-$r$ square-root factor. 
A corresponding
density matrix is
\begin{equation}
\rho=\frac{LL^{\top}}{\operatorname{tr}(LL^{\top})},
\label{eq:density}
\end{equation}
which is positive semidefinite, symmetric, and unit trace by construction, and is
thus a valid quantum state (see Suppl.). 

The overlap between two such states is measured by \emph{quantum fidelity} \cite{Rahman_2022}, which
compares the semantic subspaces spanned by two density matrices rather than the
distance between two vectors:
\begin{equation}
F(\rho_i,\rho_j)=
\left\|
\sqrt{\rho_i}\sqrt{\rho_j}
\right\|_{\mathrm{nuc}}^{2},
\label{eq:fidelity}
\end{equation}
where $\|\cdot\|_{\mathrm{nuc}}$ is the nuclear norm. Fidelity lies in $[0,1]$,
with $1$ for identical states and $0$ for orthogonal ones.

\subsection{Hyperbolic Space}
\label{sec:hyperbolic_prelim}

Hyperbolic space has constant negative curvature and volume that grows
exponentially with distance from the origin, which matches the branching factor
of a deep taxonomy: general concepts sit near the origin and specific ones near
the boundary. We use the $d$-dimensional Poincar\'e ball
$\mathbb{B}_c^{d}=\{x\in\mathbb{R}^{d}: c\|x\|^{2}<1\}$ with curvature $-c$,
$c>0$, on which the geodesic distance is
\begin{equation}
d_{\mathbb{B}}(x,y)
=
\frac{2}{\sqrt{c}}
\tanh^{-1}
\left(
\sqrt{c}
\left\|
(-x)\oplus_c y
\right\|
\right),
\label{eq:poincare_distance}
\end{equation}
where $\oplus_c$ is M\"obius addition (see Suppl.). This 
distance grows sharply near the boundary, so hierarchical relations are preserved
with little distortion.

Vector operations are not defined on a curved manifold, so we move between
$\mathbb{B}_c^{d}$ and its tangent space at a reference point $x$ using the
logarithmic and exponential maps. Writing $z=(-x)\oplus_c y$ and
$\lambda_x=2/(1-c\|x\|^{2})$,
\begin{align}
\log_x(y) &=
\frac{2}{\sqrt{c}\,\lambda_x}
\tanh^{-1}\!\left(\sqrt{c}\,\|z\|\right)
\frac{z}{\|z\|},
\label{eq:log_map}\\
\exp_x(v) &=
x\oplus_c
\left(
\tanh\!\left(\frac{\sqrt{c}\,\lambda_x\|v\|}{2}\right)
\frac{v}{\sqrt{c}\,\|v\|}
\right),
\label{eq:exp_map}
\end{align}
for $v\in T_x\mathbb{B}_c^{d}$. In DGTE-Hyperbolic, concept representations are
transformed in the tangent space and mapped back onto the ball with
Eq.~(\ref{eq:exp_map}).

\subsection{Problem Formulation}

\begin{definition}[Taxonomy]
A taxonomy $\mathcal{T}_{0}=(\mathcal{N}_{0},\mathcal{E}_{0})$ is a directed
acyclic graph with a tree-like hierarchical structure, where $\mathcal{N}_{0}$ is
the set of concepts and each edge $(p,c)\in\mathcal{E}_{0}$ denotes that $p$ is a
parent of $c$.
\end{definition}

\begin{definition}[Taxonomy Expansion]
Given $\mathcal{T}_0=(\mathcal{N}_0,\mathcal{E}_0)$ and a set of new concepts
$\mathcal{C}$, taxonomy expansion inserts each $q\in\mathcal{C}$ into
$\mathcal{T}_0$ by identifying its parent, yielding
$\mathcal{T}=(\mathcal{N}_0\cup\mathcal{C},\,\mathcal{E}_0\cup\mathcal{R})$ where
$\mathcal{R}$ is the set of predicted parent--child edges. At inference, all
candidates $p\in\mathcal{N}_0$ are ranked by a compatibility score $s(q,p)$ and
the top-$k$ are retrieved as
$\mathcal{P}_q=\operatorname{Top}\text{-}k_{\,p\in\mathcal{N}_0}\, s(q,p)$.
\end{definition}



\begin{figure}[t]
    \centering
    \includegraphics[scale=0.1]
    {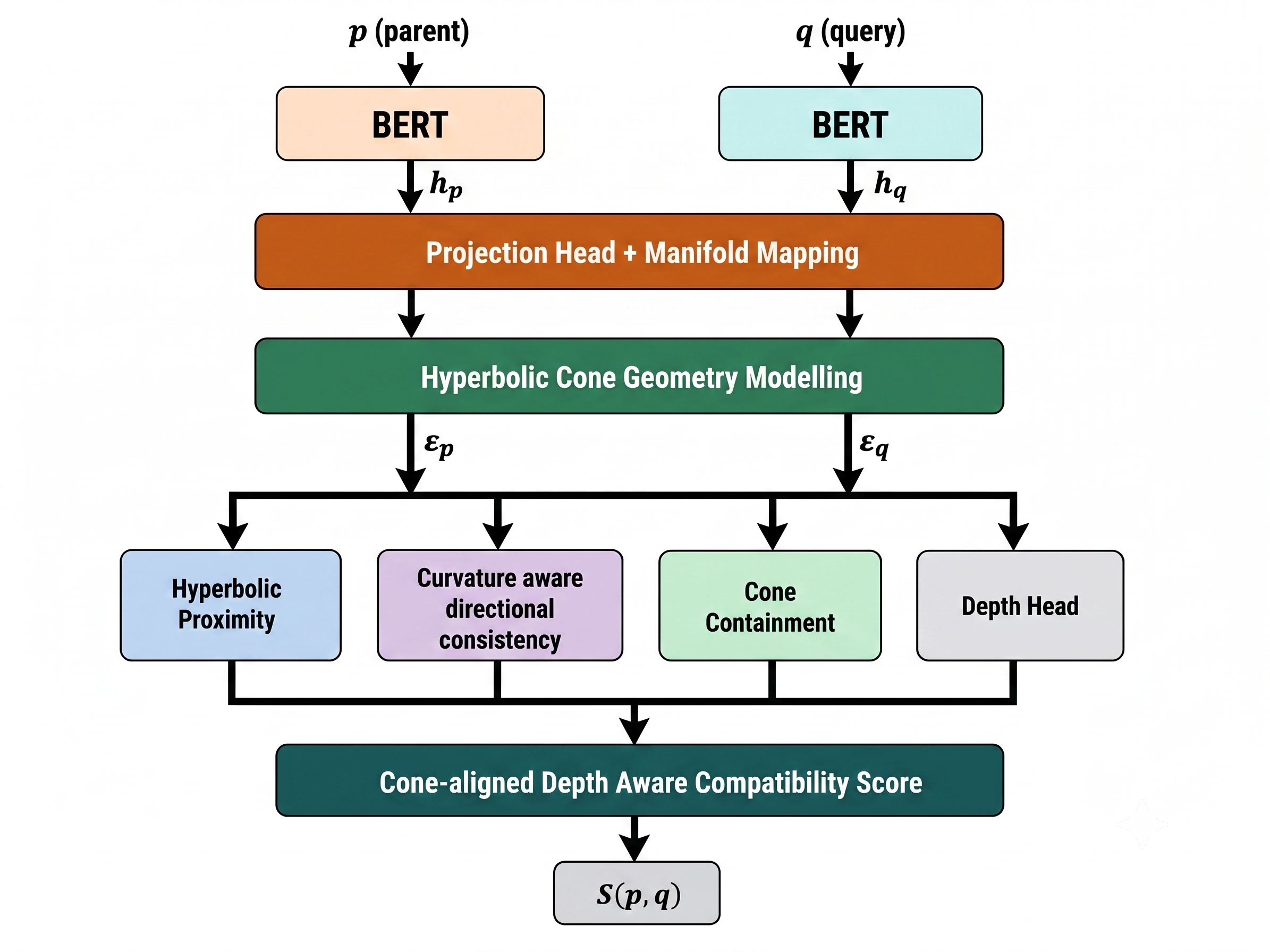}
    \caption{DGTE-Hyperbolic module architecture.}
    \label{fig:DGTE_hyperbolic}
\end{figure}

\begin{figure}[t]
    \centering
    \includegraphics[scale=0.07]
    {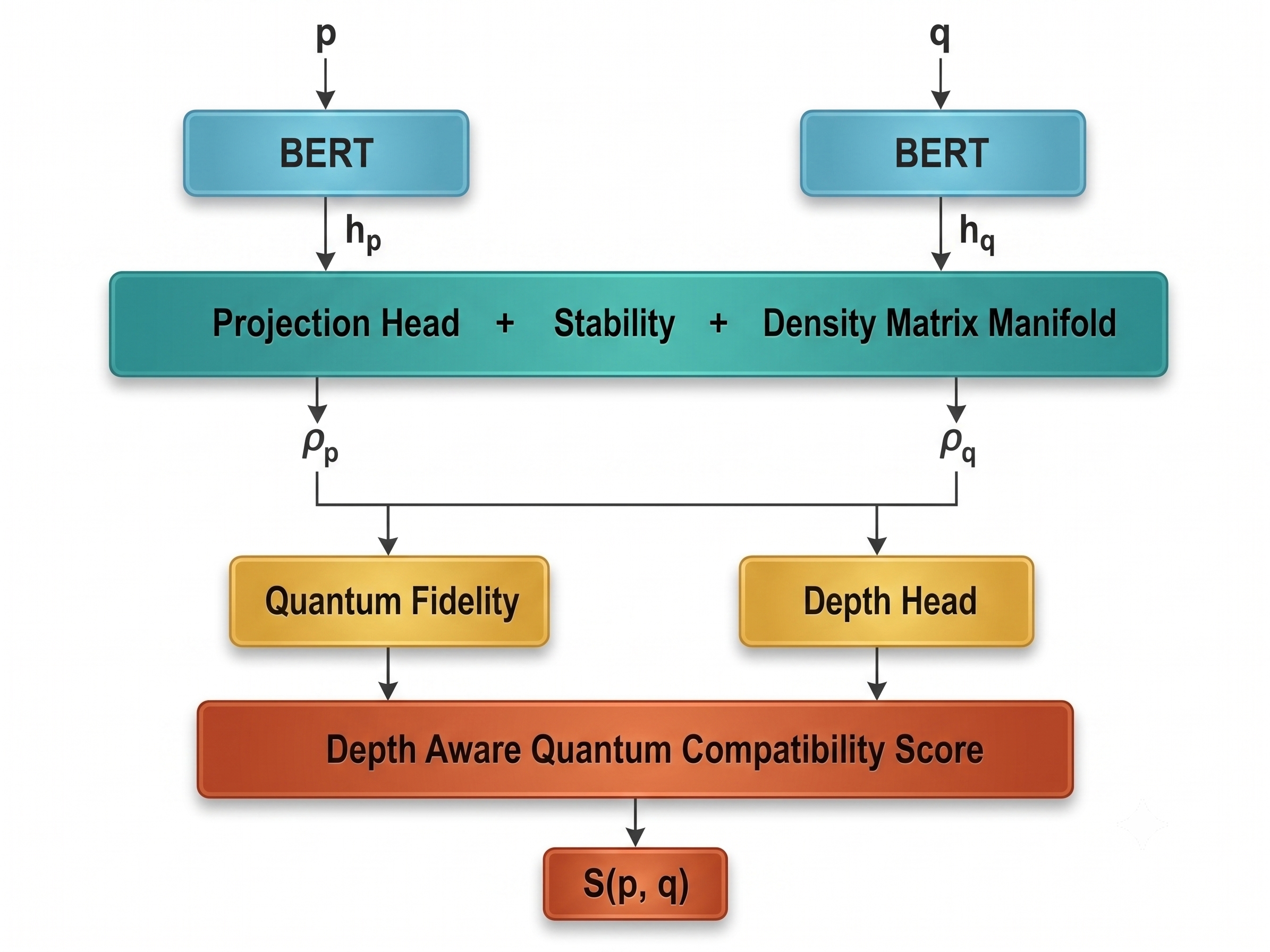}
    \caption{DGTE-Quantum module architecture.}
    \label{fig:DGTE_quantum}
\end{figure}
\section{The DGTE Framework}
This section introduces DGTE, an end-to-end framework for taxonomy expansion that learns depth aware geometry learning in quantum and hyperbolic representation spaces. We describe the overall framework and its key components in the following subsections.
\subsection{Overview} 
We started with computing the semantic representations of a candidate parent concept $p\in\mathcal{N}_0$ and a query concept $q$. During training, the query concept is sampled from the taxonomy, i.e. $q\in\mathcal{N}_0$, whereas during inference, $q\in\mathcal{C}$ denotes a previously unseen concept that will be inserted into the taxonomy. Each concept is represented by its surface name and textual definition denoted as Def, which are concatenated and fed into a standard BERT encoder. Contextualized embedding corresponding to the special \texttt{[CLS]} token from the final encoder layer is extracted as the semantic representation of concept. Formally, representations of the candidate parent and query concepts are computed as follows. 

\begin{equation}
\mathbf{h}_i=
\operatorname{BERT}_{[\mathrm{CLS}]}
(\mathrm{Name}_i\oplus\mathrm{Def}_i),
\ i\!\in\!\{p,q\}.
\label{eq:bert}
\end{equation}
where $\oplus$ denotes the concatenation operation. 

The resulting contextualized embedding is then projected into different representation spaces through dedicated projection layers to learn depth aware hierarchical representations using contrastive learning.

\subsection{Hyperbolic Projected Expansion}
The contextualized representations $\mathbf{h}_p$ and $\mathbf{h}_q$, computed in Eq.~(\ref{eq:bert}) for the candidate parent concept $p$ and the query concept $q$, are first projected into hyperbolic space through a learnable multilayer perceptron (MLP) and projected features are subsequently mapped onto the Poincare ball using exponential map in Eq.~(\ref{eq:exp_map}), producing the hyperbolic anchor representations $\mathbf{x}_p,\mathbf{x}_q\in\mathbb{B}_c^d$.

For each hyperbolic anchor $\mathbf{x}_i$, where $i\in\{p,q\}$, we jointly learn its local geometric structure in the tangent space. First, we learn semantic direction $\mathbf{v}_i$ through hyperbolic linear transformation followed by the logarithmic map and $\ell_2$ normalization. Second, we learn a complementary bending direction $\mathbf{u}_i$, which is orthogonalized with respect to $\mathbf{v}_i$ using the Gram--Schmidt process \cite{ROCHBERG20191622}. This joint learning produces an orthonormal basis $(\mathbf{v}_i,\mathbf{u}_i)$ that characterizes both the dominant semantic orientation and the local geometric variation around each concept. To complete the hyperbolic cone representation, we also learn a lightweight prediction head. The prediction head is further processed by estimating three geometric parameters: the half-angle of the cone $\theta_i$, defining the semantic coverage of the cone; the curvature parameter $\kappa_i$, governing the local hyperbolic geometry; and the proposed hierarchy depth score $s_i$, indicating the relative specificity of the concept within the taxonomy. 

Together, the hyperbolic anchor $\mathbf{x}_i$, the local orthonormal basis $(\mathbf{v}_i,\mathbf{u}_i)$, and the learned geometric parameters $(\theta_i,\kappa_i,s_i)$ define the complete geometric state of each concept. Given a candidate parent concept $p$ and a query concept $q$, their hyperbolic cone representations are defined as
\[
\mathcal{E}(i)=\left(\mathbf{x}_i,\mathbf{v}_i,\mathbf{u}_i,\theta_i,\kappa_i,s_i\right),\quad i\in\{p,q\},
\]
where $\mathbf{x}_i\in\mathbb{B}_c^d$ is the hyperbolic embedding, $(\mathbf{v}_i,\mathbf{u}_i)$ denotes the local orthonormal tangent basis, $\theta_i$ is the cone half-angle, $\kappa_i$ is the curvature parameter and $s_i$ is the hierarchy depth.
Then we compute the curvature aware directional consistency, cone containment after projecting query concept onto the tangent space of parent defined in Eq.~\ref{eq:cone_geometry}, hyperbolic proximity defined in Eq.~\ref{eq:poincare_distance}, and hierarchical depth ordering. All of these together defined a hyperbolic cone compatibility score between candidate parent and query concept defined in Eq.~\ref{eq:cone_score}.
\begin{equation}
\label{eq:cone_geometry}
\begin{aligned}
\hat{\Delta}_{p\rightarrow q}
&=
\frac{\log_{\mathbf{x}_p}(\mathbf{x}_q)}
{\left\|\log_{\mathbf{x}_p}(\mathbf{x}_q)\right\|},
\qquad
\mathbf{a}_p=
\frac{\mathbf{v}_p+2\kappa_p\mathbf{u}_p}
{\|\mathbf{v}_p+2\kappa_p\mathbf{u}_p\|},\\
r(p,q)
&=
\mathbf{a}_p^\top\hat{\Delta}_{p\rightarrow q},
\qquad
\phi(p,q)
=
\frac{\arccos\!\bigl(r(p,q)\bigr)}{\theta_p}.
\end{aligned}
\end{equation}
\begin{equation}
\label{eq:cone_score}
\begin{aligned}
S(p,q)
={}&-\alpha\, d_{\mathbb B}(p,q)
+\beta\!\left[\max\!\bigl(0,r(p,q)\bigr)\right]^3 \\
&-\gamma\,\phi(p,q)^2
+\eta\,\tanh(s_q-s_p).
\end{aligned}
\end{equation}
The proposed score jointly models hyperbolic proximity, curvature-aware directional consistency, cone containment, and hierarchical depth ordering, providing a unified geometric measure of parent-child compatibility.

\subsection{Quantum Projected Expansion}

The contextualized representations $\mathbf{h}_p$ and $\mathbf{h}_q$, computed in Eq.~(\ref{eq:bert}) for the candidate parent concept $p$ and the query concept $q$, are first projected through a learnable multilayer perceptron (MLP) to obtain low-rank latent factors $\mathbf{L}_p,\mathbf{L}_q\in\mathbb{R}^{d\times r}$. These latent factors are then transformed into quantum density matrices using Eq.~(\ref{eq:density}), yielding the quantum state representations $\rho_p$ and $\rho_q$, where each density matrix is symmetric positive semidefinite with unit trace. The density matrix represents each concept as a probabilistic quantum state capable of capturing semantic uncertainty and higher-order feature interactions. To explicitly encode hierarchical ordering, we further learn a scalar depth score $s_i$ for each concept through a lightweight depth prediction head operating on the projected quantum representation. Consequently, each concept is represented by the pair $(\rho_i,s_i)$, where $\rho_i$ captures semantic compatibility and uncertainty, while $s_i$ captures relative position of concept in taxonomy.

We compute semantic compatibility using the standard Uhlmann quantum fidelity defined in Eq.~(\ref{eq:fidelity}), which is symmetric and bounded in $[0,1]$, with larger values indicating greater semantic compatibility between two quantum states.
Since quantum fidelity is symmetric, it measures semantic compatibility but cannot distinguish hierarchical directionality. To introduce asymmetry, we combine the fidelity with the learned depth ordering and define the hierarchy-aware quantum compatibility score as
\begin{equation}
S(p,q)
=
F(\rho_p,\rho_q)^{\lambda}
+
\eta\,\tanh(s_q-s_p),
\label{eq:quantum_score}
\end{equation}
where $\lambda>0$ is a fidelity exponent that controls the influence of semantic compatibility and $\eta$ that balances the contribution of the learned depth ordering are hyperparameters. Consequently, the proposed score jointly models semantic compatibility and hierarchical ordering in the quantum density-matrix manifold, providing a geometric measure of parent--child compatibility similar to hyperbolic expansion.

\subsection{Training, Inference, and Computational Complexity}

We construct the training data in a self-supervised manner from the seed taxonomy $\mathcal{T}_0=(\mathcal{N}_0,\mathcal{E}_0)$. Each concept is treated as a query, its ground-truth parent(s) form the positive set, and all remaining concepts, excluding ancestors of the true parent(s), are considered candidate negatives. To improve discrimination, we sample a balanced set of \emph{hard negatives}, which are semantically or structurally similar to the query, and \emph{random negatives}, uniformly selected from the remaining concepts. The query, positive parent(s), and sampled negatives are independently processed by the hyperbolic and quantum modules, both of which are optimized using the same multi-parent temperature-scaled InfoNCE objective \cite{rusak2025infonceidentifyinggaptheory}, differing only in their respective compatibility scores:
{\scriptsize
\begin{equation}
\begin{split}
\mathcal{L}
=&
-\frac{1}{|\mathcal{P}(q)|}
\sum_{p\in\mathcal{P}(q)}
\log
\frac{\exp\!\left(S(p,q)/\tau\right)}
{\exp\!\left(S(p,q)/\tau\right)
+\sum_{n\in\mathcal{N}(q)}
\exp\!\left(S(n,q)/\tau\right)} ,
\end{split}
\label{eq:infonce}
\end{equation}
}
where $\mathcal{P}(q)$ and $\mathcal{N}(q)$ denote the sets of positive parents and sampled negatives for query $q$, respectively, and $\tau$ is the temperature parameter. The objective maximizes the compatibility of true parent--child pairs while suppressing negative candidates, thereby learning discriminative representations.

The training complexity is linear in the number of parent-child edges and sampled negatives. During inference, the model computes the compatibility score between the query and every candidate parent, resulting in a complexity of $\mathcal{O}(|\mathcal{N}_0|)$ per query. Since all candidate scores are evaluated in parallel using batched GPU operations, the proposed framework scales efficiently to large taxonomies.
\begin{table}[t]
\centering
\scriptsize
\caption{Statistics of the benchmark datasets. $|\mathcal{N}_0|$ and $|\mathcal{E}_0|$ represent the number of nodes and edges in the taxonomy, respectively, while $|\mathcal{D}|$ represents the taxonomy depth. For WordNet, the reported values are averaged across 114 sub-taxonomies.}
\label{tab:dataset_stats}
\begin{tabular}{lccc}
\toprule
\textbf{Dataset} & $\mathbf{|\mathcal{N}|}$ & $\mathbf{|\mathcal{E}|}$ & $\mathbf{|\mathcal{D}|}$ \\
\midrule
SemEval-Env  & 261    & 261    & 6  \\
SemEval-Sci  & 429    &  452  & 8  \\
MeSH         & 9,710  & 10,498 & 10 \\
MAG-PSY-WIKI & 10,671 & 14,080 & 6  \\
WordNet      & 20.5   & 19.5   & 3  \\
\bottomrule
\end{tabular}
\end{table}

\section{Experimental Setup}
This section presents the benchmark datasets, evaluation metrics, baseline methods, and implementation details used to evaluate the proposed DGTE framework.

\subsection{Benchmark Datasets}

We evaluate DGTE on five widely used benchmark datasets following prior works. We use two datasets from SemEval-2016 Task 13, namely SemEval-Sci and SemEval-Env \cite{bordea-etal-2015-semeval}. Then we use WordNet \cite{bansal-etal-2014-structured}, which consists of 114 depth-3 sub-taxonomies containing 10--50 concepts each. Also, we consider two large-scale taxonomies: MAG-PSY-WIKI (PSY), constructed from the Microsoft Academic Graph (MAG) \cite{10.1145/2740908.2742839}, and Medical Subject Headings (MeSH), a widely adopted clinical taxonomy for indexing and organizing medical literature \cite{article}. The statistics of all benchmark datasets are summarized in Table~\ref{tab:dataset_stats}. 

Following prior work \cite{10.1145/3366423.3380132,ijcai2022p615}, we randomly sample 10\% of the leaf nodes for the validation set and another 10\% for the test set, ensuring that the nodes in both sets retain valid parent nodes in the remaining taxonomy where each node represents a valid concept. The remaining 80\% of the nodes constitute the seed taxonomy $\mathcal{T}_0$  and are used for generating self-supervised training data.

\subsection{Evaluation Metrics}

Following prior work \cite{mishra2026quantaxo,mishra2026taxobell}, we evaluate DGTE using Accuracy (Acc), Mean Reciprocal Rank (MRR), and Wu \& Palmer Similarity (Wu\&P). Accuracy (equivalent to Hit@1) measures the proportion of query concepts whose ground-truth parent is ranked first, while MRR evaluates the average reciprocal rank of the highest-ranked correct parent. Wu \& Palmer Similarity (Wu\&P) \cite{wu-palmer-1994-verb} measures the semantic similarity between the predicted parent and the closest ground-truth parent in the taxonomy based on the depth of their lowest common ancestor. Formally,

\begin{equation}
\mathrm{Acc}
=
\frac{1}{|\mathcal{C}|}
\sum_{q\in\mathcal{C}}
\mathbb{I}
\!\left(
\min_{p\in\mathcal{P}(q)}
\operatorname{rank}(p)=1
\right),
\end{equation}

\begin{equation}
\mathrm{MRR}
=
\frac{1}{|\mathcal{C}|}
\sum_{q\in\mathcal{C}}
\frac{1}
{\min\limits_{p\in\mathcal{P}(q)}
\operatorname{rank}(p)},
\end{equation}

\begin{equation}
\mathrm{Wu\&P}
=
\frac{1}{|\mathcal{C}|}
\sum_{q\in\mathcal{C}}
\max_{p\in\mathcal{P}(q)}
\frac{
2\,\operatorname{Depth}
\!\left(
\operatorname{LCA}(\hat{p},p)
\right)
}{
\operatorname{Depth}(\hat{p})
+
\operatorname{Depth}(p)
}.
\end{equation}

Here, $\hat{p}$ denotes the predicted parent concept, $\operatorname{LCA}(\cdot,\cdot)$ is the lowest common ancestor, and $\operatorname{Depth}(\cdot)$ denotes the depth of a concept in the taxonomy. Higher values indicate better taxonomy expansion performance. Definitions of Recall@$k$ (including R@1 and R@5) and Hit@$k$ are provided in the Suppl. for completeness..  
\subsection{Baselines}

We compare DGTE with a diverse set of state-of-the-art taxonomy expansion methods spanning pre-trained language models, graph neural networks, probabilistic geometric representations, and quantum-inspired semantic learning. In chronological order, \textbf{BERT+MLP} \cite{devlin-etal-2019-bert} employs BERT representations followed by a multi-layer perceptron (MLP) for hypernymy classification. \textbf{STEAM} \cite{Yu_2020} jointly integrates contextual, structural, and syntactic features to predict parent--child relationships. \textbf{TaxoExpan} \cite{10.1145/3366423.3380132} constructs ego-networks and applies graph neural networks to capture local structural dependencies, while \textbf{Arborist} \cite{10.1145/3366423.3380271} models heterogeneous edge semantics using a dynamic large-margin ranking objective. \textbf{TEMP} \cite{liu-etal-2021-temp} fine-tunes a pre-trained language model on root-to-leaf taxonomy paths using a dynamic margin-based loss, whereas \textbf{TMN} \cite{zhang2021tmn} learns hierarchical relationships through a channel-wise gating mechanism and the fusion of primary and auxiliary matching scores. More recent geometric approaches include \textbf{BoxTaxo} \cite{ijcai2024p934}, which represents concepts as probabilistic boxes and models asymmetric parent--child relationships through box overlap optimized with a joint probabilistic objective; \textbf{QuanTaxo} \cite{mishra2026quantaxo}, which represents concepts as quantum density matrices to capture semantic uncertainty and quantum superposition for hierarchical learning; and \textbf{TaxoBell} \cite{mishra2026taxobell}, which learns Gaussian-to-box representations using an energy-based optimization framework to model asymmetric hierarchical containment.

\newcommand{\std}[2]{#1$^{\scriptscriptstyle #2}$}

\begin{table*}[t]

\centering
\scriptsize
\setlength{\tabcolsep}{3.1pt}
\caption{Performance comparison on the taxonomy expansion task averaged over three runs with different random seeds, with the standard deviation reported as superscript. \textbf{BERT+M} denotes the BERT + MLP. Best results are highlighted in bold.}
\renewcommand{\arraystretch}{1.14}

\begin{tabular}{lccc|ccc|ccc|ccc|ccc}
\toprule
\multirow{2}{*}{\textbf{Method}}
& \multicolumn{3}{c}{\textbf{SemEval16-Env}}
& \multicolumn{3}{c}{\textbf{SemEval16-Sci}}
& \multicolumn{3}{c}{\textbf{MeSH}}
& \multicolumn{3}{c}{\textbf{WordNet}}
& \multicolumn{3}{c}{\textbf{MAG-WIKI-PSY}}\\

\cmidrule(lr){2-4}
\cmidrule(lr){5-7}
\cmidrule(lr){8-10}
\cmidrule(lr){11-13}
\cmidrule(lr){14-16}

& \textbf{Acc} & \textbf{MRR} & \textbf{Wu\&P}
& \textbf{Acc} & \textbf{MRR} & \textbf{Wu\&P}
& \textbf{Acc} & \textbf{MRR} & \textbf{Wu\&P}
& \textbf{Acc} & \textbf{MRR} & \textbf{Wu\&P}
& \textbf{Acc} & \textbf{MRR} & \textbf{Wu\&P}\\

\midrule

BERT+M
& \std{12.6}{1.1} & \std{23.9}{1.6} & \std{48.3}{0.8}
& \std{12.2}{1.7} & \std{19.7}{1.4} & \std{45.1}{1.1}
& \std{3.7}{0.3} & \std{9.3}{1.7} & \std{36.3}{1.4}
& \std{9.2}{1.2} & \std{17.4}{1.3} & \std{43.5}{0.4}
& \std{7.8}{1.4} & \std{15.5}{1.1} & \std{37.1}{0.6}\\

Arborist
& \std{9.9}{3.9} & \std{27.2}{3.5} & \std{43.4}{1.6}
& \std{19.1}{5.0} & \std{32.7}{3.2} & \std{47.8}{1.8}
& \std{16.7}{1.4} & \std{21.3}{2.3} & \std{46.7}{2.0}
& \std{12.5}{3.3} & \std{27.7}{2.1} & \std{52.0}{1.2}
& \std{15.1}{2.8} & \std{28.1}{1.9} & \std{44.9}{1.5}\\

TaxoExpan
& \std{10.7}{4.1} & \std{28.7}{3.8} & \std{48.5}{1.7}
& \std{24.2}{5.4} & \std{40.3}{3.3} & \std{55.6}{1.9}
& \std{7.3}{0.5} & \std{17.1}{2.1} & \std{45.6}{1.3}
& \std{17.3}{3.5} & \std{31.1}{2.3} & \std{57.6}{1.8}
& \std{15.9}{2.2} & \std{30.4}{1.8} & \std{51.2}{1.1}\\

TMN
& \std{34.6}{3.0} & \std{41.7}{4.4} & \std{53.6}{3.5}
& \std{32.6}{2.4} & \std{46.1}{1.9} & \std{65.3}{1.5}
& \std{16.6}{1.8} & \std{23.5}{1.2} & \std{53.3}{1.7}
& \std{20.3}{1.9} & \std{35.9}{1.5} & \std{54.7}{1.3}
& \std{19.7}{2.0} & \std{34.8}{1.7} & \std{51.9}{0.3}\\

STEAM
& \std{34.1}{3.4} & \std{44.3}{2.1} & \std{65.2}{1.4}
& \std{34.8}{4.5} & \std{50.7}{2.5} & \std{72.1}{1.7}
& \std{18.2}{1.8} & \std{25.1}{3.1} & \std{54.7}{0.4}
& \std{21.4}{2.8} & \std{38.2}{1.4} & \std{59.8}{1.3}
& \std{23.5}{3.1} & \std{36.3}{1.6} & \std{53.3}{1.2}\\

BoxTaxo
& \std{32.3}{5.8} & \std{45.7}{3.2} & \std{73.1}{1.2}
& \std{26.3}{4.5} & \std{41.1}{3.1} & \std{61.6}{1.4}
& \std{16.5}{1.2} & \std{21.5}{2.9} & \std{50.2}{1.7}
& \std{22.3}{3.1} & \std{35.7}{2.7} & \std{58.6}{1.2}
& \std{21.1}{3.4} & \std{34.9}{2.9} & \std{54.0}{1.3}\\

TEMP
& \std{45.5}{8.6} & \std{59.1}{6.3} & \std{77.3}{2.8}
& \std{43.5}{7.8} & \std{57.5}{5.6} & \std{76.3}{1.5}
& \std{21.8}{1.4} & \std{27.3}{2.1} & \std{59.8}{1.2}
& \std{24.6}{5.1} & \std{37.5}{4.6} & \std{61.2}{2.3}
& \std{25.9}{2.1} & \std{38.9}{1.9} & \std{59.7}{0.3}\\

QuanTaxo
& \std{51.3}{5.9} & \std{60.3}{2.3} & \std{78.9}{4.2}
& \std{45.2}{2.4} & \std{58.0}{3.3} & \std{80.4}{1.9}
& \std{30.1}{2.4} & \std{35.3}{2.2} & \std{63.4}{0.6}
& \std{27.7}{6.2} & \std{46.6}{5.8} & \std{66.3}{3.3}
& \std{31.0}{0.6} & \std{38.0}{0.8} & \std{72.8}{1.1}\\

TaxoBell
& \std{47.3}{3.8} & \std{58.4}{1.7} & \std{75.8}{0.5}
& \std{48.0}{2.8} & \std{58.5}{1.6} & \std{75.6}{0.9}
& \std{24.8}{2.4} & \std{29.2}{2.2} & \std{60.4}{0.8}
& \std{37.1}{0.6} & \std{51.2}{1.2} & \std{73.5}{0.8}
& \std{27.5}{1.4} & \std{38.4}{1.0} & \std{61.0}{0.4}\\

\midrule

\textbf{DGTE-H}
& \std{44.9}{5.9} & \std{59.2}{3.4} & \std{78.1}{3.9}
& \std{44.1}{3.1} & \std{56.6}{4.1} & \std{82.3}{2.9}
& \std{38.8}{0.6} & \textbf{\std{44.0}{0.5}} & \textbf{\std{65.9}{1.4}}
& \std{52.5}{6.6} & \std{64.8}{4.7} & \std{73.1}{3.6}
& \std{33.8}{2.5} & \std{40.5}{1.3} & \textbf{\std{76.9}{1.7}}\\

\textbf{DGTE-Q}
& \textbf{\std{55.1}{4.4}} & \textbf{\std{66.3}{1.4}} & \textbf{\std{81.1}{1.2}}
& \textbf{\std{48.0}{5.3}} & \textbf{\std{59.7}{6.8}} & \textbf{\std{82.7}{3.1}}
& \textbf{\std{39.1}{0.4}} & \std{43.9}{0.5} & \std{64.3}{0.9}
& \textbf{\std{57.0}{2.9}} & \textbf{\std{68.5}{3.0}} & \textbf{\std{76.2}{2.4}}
& \textbf{\std{35.1}{1.2}} & \textbf{\std{42.0}{1.5}} & \std{75.6}{0.9}\\

\bottomrule
\end{tabular}
\label{tab:main_results}
\end{table*}

\section{Experimental Results}
Table~\ref{tab:main_results} compares DGTE with existing taxonomy expansion methods on five benchmark datasets. Overall, both \textbf{DGTE-Hyperbolic} (DGTE-H) and \textbf{DGTE-Quantum} (DGTE-Q) achieve competitive performance, demonstrating the effectiveness of the proposed hierarchy-aware learning framework across different geometric representations. Averaged over all datasets, DGTE-Quantum improves Accuracy, MRR, and Wu\&P over QuanTaxo by \textbf{32.63\%}, \textbf{18.94\%}, and \textbf{12.20\%}, respectively, while DGTE-Hyperbolic achieves corresponding improvements of \textbf{22.52\%}, \textbf{13.17\%}, and \textbf{11.47\%}. Compared with TaxoBell, DGTE-Quantum further improves Accuracy, MRR, and Wu\&P by \textbf{31.18\%}, \textbf{21.81\%}, and \textbf{9.08\%}, whereas DGTE-Hyperbolic achieves gains of \textbf{21.50\%}, \textbf{16.14\%}, and \textbf{8.29\%}. While DGTE-Quantum attains the strongest overall performance, the results demonstrate that incorporating explicit learnable hierarchical depth benefits both quantum and hyperbolic representations, with DGTE-Hyperbolic further leveraging a learnable hyperbolic cone geometry to model semantic containment. 

We compare DGTE and QuanTaxo in terms of training time, inference time, and inference memory consumption. Over 100 training epochs, DGTE requires approximately one-third of the training time required by QuanTaxo. During inference, DGTE-Hyperbolic requires 30 seconds and 3.2 GB of memory, while DGTE-Quantum requires 90 seconds and 3.5 GB. In contrast, QuanTaxo requires 332 seconds and 80.77 GB of memory. Thus, DGTE-Hyperbolic achieves the highest inference efficiency, reducing inference time by approximately 11× and memory consumption by approximately 25× relative to QuanTaxo. 


\subsection{Ablation Studies}

DGTE comprises two independent taxonomy expansion modules operating in different geometric spaces. \textbf{DGTE-Hyperbolic} learns hierarchy-aware cone representations in hyperbolic space through a joint cone compatibility score consisting of hyperbolic proximity ($\mathbf{P}$), curvature-aware directional consistency ($\mathbf{D}$), cone containment ($\mathbf{C}$), and hierarchical depth ordering ($\mathbf{H}$). \textbf{DGTE-Quantum} employs a hierarchy-aware quantum compatibility score that combines quantum fidelity ($\mathbf{F}$) with a learned depth-based ordering to model semantic compatibility and hierarchical asymmetry. We evaluate the contribution of each component by progressively removing it and measuring the resulting performance in a single-seed run on representative WordNet and MeSH splits. The ablation results are reported in Tables~\ref{tab:hyper_ablation} and~\ref{tab:quantum_ablation}.

\paragraph{Hyperbolic Cone Module.}
Table~\ref{tab:hyper_ablation} reports the ablation results from a single-seed run on a representative WordNet split. The results show that every component contributes complementary hierarchical information. Among the individual components, removing cone containment ($\mathbf{C}$) causes the largest degradation, reducing Accuracy by \textbf{18.47\%}, MRR by \textbf{9.32\%}, and R@1 by \textbf{18.11\%}, highlighting the importance of explicitly modeling semantic containment. Removing hyperbolic proximity ($\mathbf{P}$), hierarchical depth ordering ($\mathbf{H}$), and curvature-aware directional consistency ($\mathbf{D}$) decreases Accuracy by \textbf{10.15\%}, \textbf{7.25\%}, and \textbf{5.80\%}, respectively, confirming that manifold proximity, hierarchy-aware asymmetry, and semantic direction provide complementary geometric cues. Removing multiple components further amplifies the degradation, while simultaneously removing $\mathbf{P}$, $\mathbf{D}$, and $\mathbf{C}$ causes the model to collapse, yielding nearly zero Accuracy and R@1. Overall, these results demonstrate that the proposed hyperbolic cone compatibility score relies on the joint interaction of proximity, directional consistency, containment, and hierarchical depth for accurate taxonomy expansion.

\paragraph{Quantum Geometry Module.}
Table~\ref{tab:quantum_ablation} shows the quantum ablation results obtained from single-seed runs on representative WordNet and MeSH splits. Quantum fidelity ($\mathbf{F}$) serves as the primary semantic matching component. On WordNet, removing fidelity reduces Accuracy, MRR, and R@1 by \textbf{98.55\%}, \textbf{96.27\%}, and \textbf{98.54\%}, respectively, whereas removing hierarchical depth ordering ($\mathbf{H}$) decreases Accuracy and R@1 by \textbf{32.92\%} and \textbf{32.32\%}. A similar trend is observed on MeSH, where removing fidelity causes the model to collapse, reducing Accuracy and R@1 to zero while decreasing MRR by \textbf{98.62\%}. Removing hierarchical depth ordering lowers Accuracy, R@1 and MRR by \textbf{17.67\%}, and \textbf{8.92\%}, respectively. These results indicate that quantum fidelity effectively captures semantic similarity and the proposed depth head introduces the hierarchical asymmetry required to distinguish valid parent concepts from semantically similar alternatives.

\begin{table}[t]
\centering
\scriptsize
\setlength{\tabcolsep}{2pt}
\caption{Ablation study of \textbf{DGTE-Hyperbolic} on a single-seed run of WordNet split.
}
\label{tab:hyper_ablation}
\begin{tabular}{l|c|c|c|c|c|c|c|c|c}
\toprule
\textbf{Metric} & \textbf{DGTE} & $\sim \mathbf{P}$ & $\sim \mathbf{D}$ & $\sim \mathbf{C}$ & $\sim \mathbf{H}$ & $\sim \mathbf{P}$ & $\sim \mathbf{D}$ & $\sim \mathbf{D}$ & $\sim \mathbf{P}$ \\
  & -H  & & & & & $ \mathbf{H}$ & $ \mathbf{C}$ & $ \mathbf{C},\mathbf{H}$ & $\mathbf{D},\mathbf{C}$ \\
\midrule
\textbf{Acc}
& \textbf{60.00}
& 53.91
& 56.52
& 48.92
& 55.65
& 53.58
& 56.52
& 55.22
& 0.00 \\
\textbf{MRR}
& \textbf{71.02}
& 65.78
& 68.29
& 63.63
& 68.58
& 65.37
& 67.91
& 66.92
& 2.99 \\
\textbf{R@1}
& \textbf{59.74}
& 53.68
& 56.28
& 48.92
& 55.41
& 53.25
& 56.28
& 54.98
& 0.00 \\
\bottomrule
\end{tabular}
\end{table}

\begin{table}
\centering
\scriptsize
\setlength{\tabcolsep}{6.0pt}
\caption{Ablation study of \textbf{DGTE-Quantum} on single-seed runs of representative WordNet and MeSH splits.
}
\label{tab:quantum_ablation}
\begin{tabular}{llccc}
\toprule
\textbf{Dataset} & \textbf{Configuration} & \textbf{Acc} & \textbf{MRR} & \textbf{R@1} \\
\midrule
\multirow{3}{*}{WordNet}
& \textbf{DGTE-Quantum} & \textbf{60.00} & \textbf{71.02} & \textbf{59.74} \\
& w/o $\mathbf{F}$ & 0.87 & 2.65 & 0.87 \\
& w/o $\mathbf{H}$ & 40.25 & 58.60 & 40.43 \\
\midrule
\multirow{3}{*}{MeSH}
& \textbf{DGTE-Quantum} & \textbf{39.18} & \textbf{43.71} & \textbf{31.02} \\
& w/o $\mathbf{F}$ & 0.00 & 0.54 & 0.00 \\
& w/o $\mathbf{H}$ & 32.26 & 39.81 & 25.54 \\
\bottomrule
\end{tabular}
\end{table}
\subsection{Further Discussions}
\paragraph{Impact of projection dimensionality.}

\begin{figure}[t]
\centering
\begin{tikzpicture}

\begin{axis}[
name=Q,
width=0.45\columnwidth,
height=3.0cm,
ybar,
bar width=3pt,
enlarge x limits=0.18,
ylabel={Performance (\%)},
xlabel={Dimension},
symbolic x coords={8,16,32,48},
xtick=data,
ymin=45,ymax=85,
grid=major,
grid style={gray!20},
major grid style={gray!20},
title={(a) DGTE-Quantum},
title style={font=\scriptsize},
tick label style={font=\scriptsize},
label style={font=\scriptsize},
legend to name=dimlegend,
legend columns=3,
legend style={
draw=none,
font=\scriptsize,
column sep=4pt
}
]

\addplot[fill=blue!70] coordinates {
(8,48.70)
(16,58.44)
(32,58.70)
(48,61.47)
};
\addlegendentry{Acc}

\addplot[fill=orange!80] coordinates {
(8,59.99)
(16,69.33)
(32,70.69)
(48,72.49)
};
\addlegendentry{MRR}

\addplot[fill=green!70!black] coordinates {
(8,67.62)
(16,76.33)
(32,79.01)
(48,81.04)
};
\addlegendentry{Wu\&P}

\end{axis}

\begin{axis}[
at={(Q.east)},
anchor=west,
xshift=0.20cm,
width=0.45\columnwidth,
height=3.0cm,
ybar,
bar width=3pt,
enlarge x limits=0.18,
xlabel={Dimension},
symbolic x coords={16,32,64,128,256},
xtick=data,
ymin=40,ymax=82,
grid=major,
grid style={gray!20},
major grid style={gray!20},
title={(b) DGTE-Hyperbolic},
title style={font=\scriptsize},
tick label style={font=\scriptsize},
label style={font=\scriptsize},
yticklabels={}
]

\addplot[fill=blue!70] coordinates {
(16,41.74)
(32,50.87)
(64,52.61)
(128,60.00)
(256,56.96)
};

\addplot[fill=orange!80] coordinates {
(16,60.81)
(32,62.02)
(64,62.91)
(128,71.02)
(256,68.25)
};

\addplot[fill=green!70!black] coordinates {
(16,54.41)
(32,69.76)
(64,72.91)
(128,78.90)
(256,76.52)
};

\end{axis}

\end{tikzpicture}

\vspace{1mm}
\pgfplotslegendfromname{dimlegend}

\caption{Impact of projection dimensionality on the WordNet dataset for (a) DGTE-Quantum and (b) DGTE-Hyperbolic.}
\label{fig:dimension}
\end{figure}
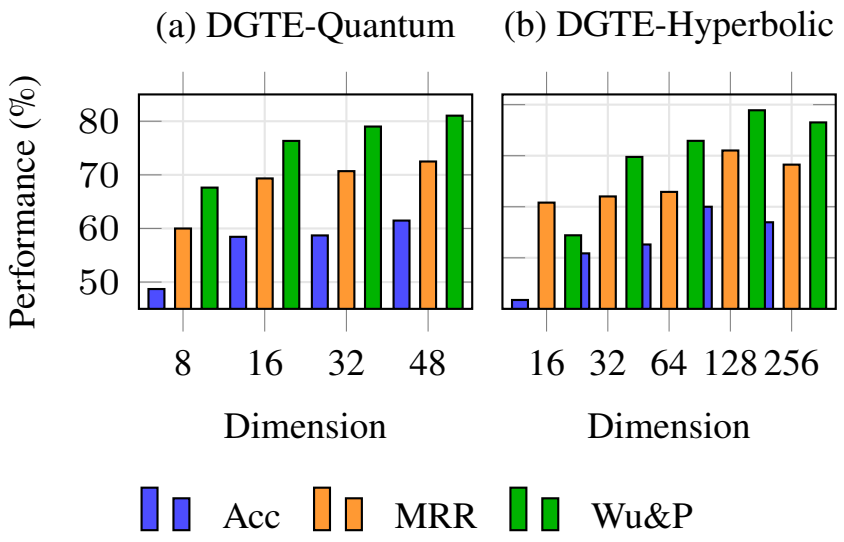

We study the effect of projection dimensionality from Euclidean BERT embeddings to the target geometric space, keeping all other hyperparameters fixed. As shown in Figure~\ref{fig:dimension}, increasing the quantum dimension from $8$ to $48$ consistently improves all metrics, while the hyperbolic model performs best at $128$ dimensions. Performance slightly declines at $256$ dimensions, indicating diminishing returns and mild over-parameterization. Overall, sufficient dimensionality is essential for capturing hierarchical structure, whereas excessively large embeddings offer limited benefit.

\paragraph{Impact of the fidelity exponent.}

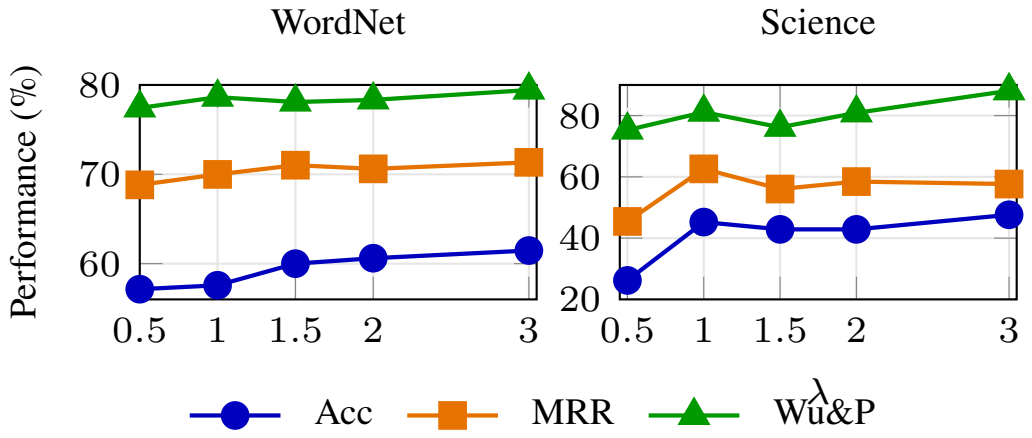
\begin{figure}[t]
\centering
\begin{tikzpicture}

\begin{axis}[
name=WN,
width=0.5\columnwidth,
height=3.0cm,
xlabel={$\lambda$},
ylabel={Performance (\%)},
title={WordNet},
title style={font=\scriptsize},
xmin=0.5,xmax=3.05,
ymin=56,ymax=80,
xtick={0.5,1,1.5,2,3},
grid=major,
grid style={gray!20},
tick label style={font=\scriptsize},
label style={font=\scriptsize},
legend style={
draw=none,
font=\scriptsize,
legend columns=3,
at={(1.0,-0.36)},
anchor=north,
column sep=4pt
},
]

\addplot[
blue!75!black,
thick,
mark=*,
mark size=2.3pt
] coordinates{
(0.5,57.14)
(1,57.58)
(1.5,60.00)
(2,60.61)
(3,61.47)
};
\addlegendentry{Acc}

\addplot[
orange!90!black,
thick,
mark=square*,
mark size=2.3pt
] coordinates{
(0.5,68.82)
(1,69.99)
(1.5,71.02)
(2,70.61)
(3,71.34)
};
\addlegendentry{MRR}

\addplot[
green!60!black,
thick,
mark=triangle*,
mark size=2.8pt
] coordinates{
(0.5,77.43)
(1,78.63)
(1.5,78.09)
(2,78.33)
(3,79.43)
};
\addlegendentry{Wu\&P}

\end{axis}

\begin{axis}[
at={(WN.east)},
anchor=west,
xshift=0.55cm,
width=0.5\columnwidth,
height=3.0cm,
xlabel={$\lambda$},
ylabel={},
title={Science},
title style={font=\scriptsize},
xmin=0.45,xmax=3.05,
ymin=20,ymax=90,
xtick={0.5,1,1.5,2,3},
grid=major,
grid style={gray!20},
tick label style={font=\scriptsize},
label style={font=\scriptsize},
]

\addplot[
blue!75!black,
thick,
mark=*,
mark size=2.3pt
] coordinates{
(0.5,26.19)
(1,45.24)
(1.5,42.86)
(2,42.86)
(3,47.62)
};

\addplot[
orange!90!black,
thick,
mark=square*,
mark size=2.3pt
] coordinates{
(0.5,45.45)
(1,62.61)
(1.5,56.03)
(2,58.46)
(3,57.66)
};

\addplot[
green!60!black,
thick,
mark=triangle*,
mark size=2.8pt
] coordinates{
(0.5,75.28)
(1,81.12)
(1.5,76.19)
(2,80.90)
(3,88.10)
};

\end{axis}

\end{tikzpicture}
\caption{Effect of the fidelity exponent $\lambda$ on the hierarchy-aware quantum compatibility score for the WordNet and Science datasets.}
\label{fig:fidelity_lambda}
\end{figure}

We study the fidelity exponent $\lambda$ in Eq.~(\ref{eq:quantum_score}), which controls the contribution of quantum fidelity to the hierarchy-aware compatibility score. As shown in Figure~\ref{fig:fidelity_lambda}, larger values of $\lambda$ improve Accuracy and Wu\&P, with $\lambda=3.0$ performing best on both WordNet and Science. In contrast, MRR peaks at $\lambda=1.5$ on WordNet and $\lambda=1.0$ on Science. Thus, moderate fidelity amplification improves semantic discrimination, although the optimal value depends on the evaluation metric and dataset.

\begin{figure}[t]
\centering
\begin{tikzpicture}

\begin{axis}[
name=E,
width=0.47\columnwidth,
height=3.0cm,
ybar,
bar width=3pt,
enlarge x limits=0.18,
ylabel={Performance (\%)},
xlabel={Negative Samples},
symbolic x coords={8,16,32,40,64},
xtick=data,
ymin=50,ymax=85,
grid=major,
grid style={gray!20},
major grid style={gray!20},
title={\footnotesize Environment},
tick label style={font=\scriptsize},
label style={font=\scriptsize},
legend to name=neglegend,
legend columns=3,
legend style={
draw=none,
font=\scriptsize,
column sep=4pt
}
]

\addplot[
fill={rgb,255:red,76;green,114;blue,176},
draw=black!20
] coordinates {
(8,61.54)
(16,61.54)
(32,61.54)
(40,61.54)
(64,53.85)};
\addlegendentry{Acc}

\addplot[
fill={rgb,255:red,72;green,182;blue,163},
draw=black!20
] coordinates {
(8,68.77)
(16,68.04)
(32,69.20)
(40,68.29)
(64,65.67)};
\addlegendentry{MRR}

\addplot[
fill={rgb,255:red,233;green,123;blue,91},
draw=black!20
] coordinates {
(8,80.76)
(16,80.14)
(32,79.33)
(40,79.63)
(64,80.46)};
\addlegendentry{Wu\&P}

\end{axis}

\begin{axis}[
at={(E.east)},
anchor=west,
xshift=0.35cm,
width=0.47\columnwidth,
height=3.0cm,
ybar,
bar width=3pt,
enlarge x limits=0.18,
xlabel={Negative Samples},
symbolic x coords={8,16,32,40,64},
xtick=data,
ymin=55,ymax=85,
grid=major,
grid style={gray!20},
major grid style={gray!20},
title={\footnotesize WordNet},
tick label style={font=\scriptsize},
label style={font=\scriptsize},
yticklabels={}
]

\addplot[
fill={rgb,255:red,76;green,114;blue,176},
draw=black!20
] coordinates {
(8,59.13)
(16,61.47)
(32,60.17)
(40,63.04)
(64,64.35)};

\addplot[
fill={rgb,255:red,72;green,182;blue,163},
draw=black!20
] coordinates {
(8,68.24)
(16,70.28)
(32,70.18)
(40,72.37)
(64,73.71)};

\addplot[
fill={rgb,255:red,233;green,123;blue,91},
draw=black!20
] coordinates {
(8,76.21)
(16,78.13)
(32,78.99)
(40,81.36)
(64,81.11)};
\end{axis}

\end{tikzpicture}

\vspace{1mm}
\pgfplotslegendfromname{neglegend}

\caption{Effect of the number of negative samples per positive instance during training on the Environment and WordNet datasets.}
\label{fig:negative_samples}
\end{figure}
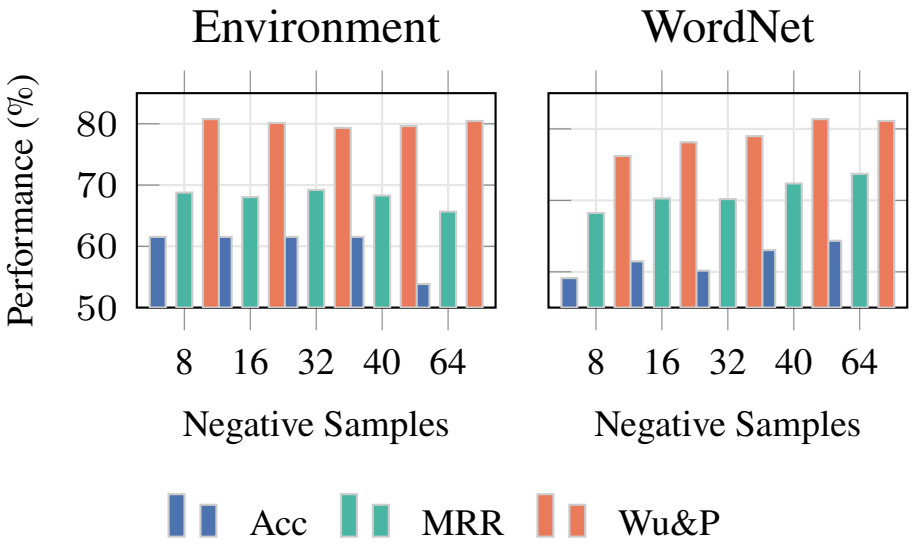
\paragraph{Effect of the number of negative samples.}
We further analyze the impact of the number of negative samples used for each positive parent--child pair during contrastive training. Figure~\ref{fig:negative_samples} reports the results on the Environment and WordNet datasets. On the Environment dataset, the model exhibits stable performance for 8-40 negative samples, whereas using 64 negatives leads to a noticeable decline in Accuracy and MRR without improving overall discrimination. In contrast, the WordNet dataset consistently benefits from increasing the number of negative samples, achieving the best overall performance with 64 negatives. These observations indicate that the optimal number of negative samples depends on the complexity of the taxonomy, where simpler taxonomies require only a moderate number of negatives, while larger taxonomies benefit from a richer set of negative examples for improved parent-child discrimination.


\paragraph{Impact of Explicit Relative-Depth Modeling.}
To examine the contribution of the depth head, we evaluate the relative-depth term $\eta\,\tanh(s_q-s_p)$ against parameter-matched models without explicit depth modeling. Across WordNet and MeSH, DGTE simultaneously satisfies all three hierarchical ordering constraints (parent–query, ancestor–parent, and parent–sibling) for 79.57\% and 76.89\% of queries, respectively, compared to only 5.65\% and 3.46\% for the baselines. Further, learned depths exhibit stronger Spearman correlations with actual taxonomy depths (0.461 vs. 0.006 on WordNet and 0.328 vs. $-0.066$ on MeSH). These results demonstrate that explicit relative-depth modeling captures a more general representation of hierarchical structure than absolute-depth estimation or pairwise relationships alone, improving the identification of appropriate parents and their hierarchical positions.
\section{Conclusion}

This paper presented \textbf{DGTE}, a depth-aware geometric framework for taxonomy expansion that explicitly models hierarchical directionality through a learnable depth head. We instantiated the framework in hyperbolic and quantum spaces, resulting in DGTE-Hyperbolic and DGTE-Quantum. Experimental results on five benchmark datasets demonstrate that DGTE achieves competitive and state-of-the-art performance while being significantly more computationally efficient than recent state-of-the-art geometric taxonomy expansion approach. Extensive ablation studies further validate effectiveness of proposed learnable depth head in both hyperbolic and quantum spaces, as well as the contribution of learnable hyperbolic cone geometry to hierarchy modeling.

\appendix
\section{Preliminaries}
\subsection{Quantum Space}
\subsubsection{Quantum States}
\label{sec:quantum_prelim_2}

Quantum states provide a probabilistic representation of systems in quantum mechanics and are widely adopted in machine learning to model uncertainty and multi-faceted latent representations. Unlike conventional vector embeddings, which represent a concept as a single point in the embedding space, quantum states capture a probability distribution over multiple latent semantic components using density matrices.

Formally, let $L\in\mathbb{R}^{d\times r}$ denote a rank-$r$ square-root factor. The corresponding density matrix is defined as


where $\operatorname{tr}(\cdot)$ denotes the trace of the matrix. By construction, $\rho$ satisfies the fundamental properties of a valid quantum state,

\begin{equation}
\rho \succeq 0,\qquad
\rho=\rho^{\top},\qquad
\operatorname{tr}(\rho)=1,
\label{eq:density_properties}
\end{equation}

indicating that the density matrix is positive semidefinite, symmetric (Hermitian in the complex-valued case), and trace normalized. These properties allow density matrices to model uncertainty and superpositions over multiple latent semantic components. Consequently, a concept can simultaneously encode multiple semantic aspects, making quantum states particularly suitable for representing concepts with hierarchical or ambiguous semantics.

\subsubsection{Quantum State Overlap}

To measure the similarity between two quantum states, quantum information theory employs \emph{quantum fidelity}, originally introduced by Uhlmann  and later formalized by Jozsa. Unlike Euclidean distance, which measures the separation between individual vectors, quantum fidelity quantifies the overlap between the semantic subspaces represented by two density matrices.

Given two concepts represented by density matrices $\rho_i$ and $\rho_j$, their quantum fidelity is defined as


where $\|\cdot\|_{\mathrm{nuc}}$ denotes the nuclear norm. Quantum fidelity is bounded as

\begin{equation}
0 \leq F(\rho_i,\rho_j) \leq 1,
\label{eq:fidelity_bound}
\end{equation}

where values close to $1$ indicate highly overlapping quantum states, while values close to $0$ correspond to nearly orthogonal semantic representations. Since fidelity evaluates the overlap between complete quantum states, it naturally captures shared semantic structures and latent semantic relationships, making it particularly well suited for hierarchical representation learning.

\subsection{Hyperbolic Space}
\label{sec:hyperbolic_prelim_2}
Hyperbolic geometry is a non-Euclidean space with constant negative curvature that naturally captures hierarchical structures. Its volume grows exponentially with distance from the origin, providing sufficient representational capacity for the increasing number of concepts across hierarchy levels. Consequently, general concepts are typically embedded near the origin, whereas more specific concepts are positioned closer to the boundary

A widely used model of hyperbolic geometry is the $d$-dimensional Poincaré ball, defined as

\begin{equation}
\mathbb{B}_c^{d}
=
\left\{
x\in\mathbb{R}^{d}
:
c\|x\|^{2}<1
\right\},
\label{eq:poincare_ball}
\end{equation}

where $c>0$ denotes the curvature parameter and the manifold has constant negative curvature $-c$. The geodesic distance between two points $x,y\in\mathbb{B}_c^{d}$ is given by


where $\oplus_c$ denotes the Möbius addition operator. The Poincaré distance increases rapidly as points approach the boundary of the ball, allowing hyperbolic embeddings to preserve hierarchical relationships with less distortion.

Since vector operations are not directly defined on curved manifolds, points are commonly projected onto a local Euclidean tangent space using the logarithmic map. Given a reference point $x\in\mathbb{B}_c^{d}$, the logarithmic map of a point $y$ is defined as
Conversely, the exponential map projects a tangent vector back onto the hyperbolic manifold. Given a tangent vector $v\in T_x\mathbb{B}_c^{d}$ at the reference point $x$, the exponential map is defined as


where
\[
\lambda_x=\frac{2}{1-c\|x\|^{2}}
\]
is a scaling factor that accounts for the curvature of the Poincaré ball around the reference point $x$ 

The logarithmic and exponential maps establish a bidirectional correspondence between the hyperbolic manifold and its local Euclidean tangent space. In our framework, concept representations are first transformed into the tangent space for Euclidean operations and are subsequently mapped back onto the Poincaré ball using the exponential map, enabling geometry-aware hierarchical representation learning.

\section{Evaluation Metrics}
Following prior works \cite{mishra2026quantaxo, mishra2026taxobell}, we evaluate the proposed framework using Accuracy (Acc), Hit@$k$, Recall@$k$, Mean Reciprocal Rank (MRR), and Wu \& Palmer Similarity (Wu\&P). Let $\mathcal{C}$ denote the set of query concepts. For each query concept $q\in\mathcal{C}$, let $\mathcal{P}(q)$ denote the set of ground-truth parent concepts and let $\mathcal{R}(q)$ denote the ranked list of candidate parents predicted by the model according to their compatibility scores.

Accuracy (Acc), which is equivalent to Hit@1, measures the percentage of query concepts for which one ground-truth parent is ranked first,

\begin{equation}
\mathrm{Acc}
=
\mathrm{Hit@1}
=
\frac{1}{|\mathcal{C}|}
\sum_{q\in\mathcal{C}}
\mathbb{I}
\!\left(
\min_{p\in\mathcal{P}(q)}
\operatorname{rank}(p)
=1
\right),
\end{equation}

where $\mathbb{I}(\cdot)$ denotes the indicator function.

Hit@$k$ measures the percentage of query concepts for which at least one ground-truth parent appears within the top-$k$ predicted candidates,

\begin{equation}
\mathrm{Hit@}k
=
\frac{1}{|\mathcal{C}|}
\sum_{q\in\mathcal{C}}
\mathbb{I}
\!\left(
\min_{p\in\mathcal{P}(q)}
\operatorname{rank}(p)
\le k
\right).
\end{equation}

Recall@$k$ measures the proportion of all ground-truth parent concepts retrieved within the top-$k$ predictions,

\begin{equation}
\mathrm{Recall@}k
=
\frac{
\sum\limits_{q\in\mathcal{C}}
\left|
\left\{
p\in\mathcal{P}(q):
\operatorname{rank}(p)\le k
\right\}
\right|
}{
\sum\limits_{q\in\mathcal{C}}
|\mathcal{P}(q)|
}.
\end{equation}

Mean Reciprocal Rank (MRR) computes the average reciprocal rank of the highest-ranked ground-truth parent,

\begin{equation}
\mathrm{MRR}
=
\frac{1}{|\mathcal{C}|}
\sum_{q\in\mathcal{C}}
\frac{1}{
\min\limits_{p\in\mathcal{P}(q)}
\operatorname{rank}(p)
}.
\end{equation}

Wu \& Palmer Similarity \cite{wu-palmer-1994-verb} evaluates the semantic similarity between the predicted parent and the closest ground-truth parent in the taxonomy,

\begin{equation}
\mathrm{Wu\&P}
=
\frac{1}{|\mathcal{C}|}
\sum_{q\in\mathcal{C}}
\max_{p\in\mathcal{P}(q)}
\frac{
2\,\operatorname{Depth}
\!\left(
\operatorname{LCA}(\hat{p},p)
\right)
}{
\operatorname{Depth}(\hat{p})
+
\operatorname{Depth}(p)
},
\end{equation}

where $\hat{p}$ denotes the predicted parent concept, $\operatorname{LCA}(\cdot,\cdot)$ is the lowest common ancestor of two concepts in the taxonomy, and $\operatorname{Depth}(\cdot)$ denotes the depth of a concept. Higher values of Accuracy, Hit@$k$, Recall@$k$, MRR, and Wu\&P indicate better taxonomy expansion performance. Following \cite{mishra2026quantaxo}, we evaluate DGTE using three standard evaluation metrics: Accuracy (Acc), Mean Reciprocal Rank (MRR), and Wu \& Palmer Similarity (Wu\&P).

\section{Euclidean Cone Geometry}

\subsection{Euclidean Projected Expansion}
The contextualized representations $\mathbf{h}_p$ and $\mathbf{h}_q$ obtained from $\mathbf{BERT}_{[\mathrm{CLS}]}$ are projected through a learnable MLP to produce Euclidean embeddings $\mathbf{x}_p,\mathbf{x}_q\in\mathbb{R}^d$. Similar to the hyperbolic formulation, each concept is additionally associated with a learnable cone axis, aperture, curvature factor, and hierarchical depth score, yielding the representation $(\mathbf{x}_i,\mathbf{a}_i,\theta_i,\kappa_i,s_i)$. The parent--child compatibility is computed using the hierarchy-aware Euclidean cone score
\begin{equation}
\begin{aligned}
S(p,q)=&
-\alpha\|\mathbf{x}_p-\mathbf{x}_q\|_2
+\beta\,\mathrm{ReLU}(\delta(p,q))^{3}
\\
&
-\gamma
\left(
\frac{\phi(p,q)}{\theta_p}
\right)^2
+\eta\tanh(s_q-s_p)
+\zeta\cos(\theta_p),
\end{aligned}
\label{eq:euclidean_score}
\end{equation}
where the first term encourages spatial proximity between the parent and query concepts, the second rewards directional alignment with the learned cone axis, the third penalizes angular deviations outside the cone, the fourth explicitly enforces the hierarchical depth ordering through the learned depth difference, and the final term regularizes the learnable cone aperture to favor compact and discriminative cones. Together, these components transform Euclidean distance into an asymmetric hierarchy-aware compatibility measure capable of modeling semantic proximity, directional consistency, and taxonomic ordering simultaneously.

\subsection{Impact of Learning Cone Geometry in Euclidean Space.}
To investigate whether the proposed cone formulation is effective for taxonomy expansion, we also learn the cone geometry in Euclidean space, denoted as $\textbf{DGTE-Euclidean}$. The detailed Euclidean formulation is provided in the Appendix~D, and the reported results are averaged over three independent random seeds. DGTE-Euclidean achieves substantial improvements over QuanTaxo by achieveing an accuracy 51.6, MRR 63.5 and R@1 78.5. It demonstrates that learning an explicit cone representation is beneficial even in Euclidean space and effectively captures asymmetric parent-child relations in the taxonomy.

\section{Implementation Details}

We implement DGTE using PyTorch and adopt BERT-base-uncased as the default pre-trained language model, which provides a 768-dimensional contextualized embedding from the \texttt{[CLS]} token. For geometric representation learning, the contextualized concept embeddings are projected into a 32- or 48-dimensional quantum state space and a 128-dimensional hyperbolic space for the quantum and hyperbolic frameworks, respectively. The remaining hyperparameters, including batch size, learning rate, optimizer settings, and geometry-specific parameters, are specified in separate configuration files for each benchmark dataset.

All experiments are conducted on a single NVIDIA H200 GPU with 80 GB of memory. We train the model for a maximum of 150 epochs on the smaller SemEval-Sci and SemEval-Env datasets, and up to 80 epochs on the larger MeSH, MAG-PSY-WIKI, and WordNet datasets. Early stopping with a patience of 20 epochs is employed based on validation performance, and the checkpoint achieving the best validation performance is selected for final evaluation.

\section{Additional Analyses}

\paragraph{Relative-Depth Ablations.}
To assess the contribution of the learned depth head, we compare DGTE against three alternatives: a true-depth prior, fixed-depth assignment, and a parameter-matched model without the depth head. Keeping input representations, dataset splits, model configurations, and numerical precision identical, DGTE achieves 56.96\% and 39.56\% accuracy on WordNet and MeSH, respectively. In comparison, the true-depth prior, fixed-depth, and parameter-matched variants achieve 40.87\%, 44.78\%, and 40.87\% on WordNet, and 34.64\%, 35.60\%, and 33.13\% on MeSH, respectively.

We further replace the learned relative-depth head with positional embeddings. The relative and true positional-embedding variants achieve 53.91\%/38.44\% and 46.96\%/35.01\% accuracy on WordNet/MeSH, respectively, compared with 56.96\%/39.56\% for DGTE. These results support learning relative depth directly from node representations rather than relying solely on positional information.

\paragraph{Learned Cone Geometry.}
In the hyperbolic variant, curvature $c$ is learned through a Softplus parameterization and decreases from 0.69 to 0.45 during training on WordNet. The aperture is parameterized as $\theta_p=(\pi/2)\operatorname{sigmoid}(\cdot)$, bounding it between $0^\circ$ and $90^\circ$, while the non-negative bend $\kappa_p=\operatorname{softplus}(\cdot)$ tilts the cone axis toward a second learned direction. Together, these parameters define a learnable, bent cone-like geometry with a soft angular penalty.

Across 1,847 WordNet training nodes, the learned aperture is $52.8^\circ\pm0.8^\circ$ (range: $50^\circ$--$55^\circ$), and the bend is $0.65\pm0.02$. The angular penalty provides a differentiable directional signal for parent ranking, allowing the learned cone to act as a soft directional prior in modeling hierarchical relationships.

\paragraph{Relationship to Existing Geometric Approaches.}
HyperExpan employs relative (parent, child, or self) and absolute positional embeddings to encode taxonomic positions, which are processed through a hyperbolic graph neural network. In contrast, DGTE employs a learned depth head to estimate relative depth between query--parent pairs and incorporates their depth difference into scoring. Importantly, the learned relative depth explicitly models hierarchical depth relationships rather than serving merely as a ranking parameter. Thus, DGTE explores a complementary approach to depth modeling across Euclidean, hyperbolic, and quantum representation spaces.

QuanTaxo constructs quantum-inspired representations using superposition and employs trace and diagonal features for scoring. In contrast, DGTE uses Uhlmann fidelity to measure similarity between quantum states and complements it with a directional relative-depth term. Superposition constructs quantum states, whereas fidelity measures similarity between states; they are not interchangeable. Moreover, trace overlap is generally not equivalent to fidelity for mixed quantum states.

\paragraph{Impact of the Depth Weight $\eta$}

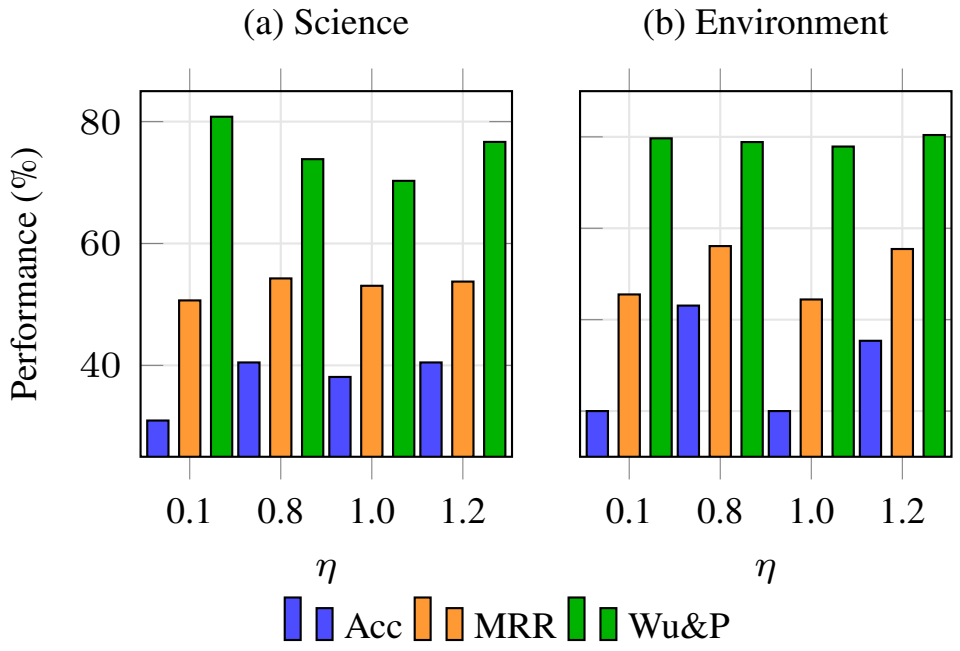
\begin{figure}[t]
\centering
\begin{tikzpicture}

\begin{axis}[
name=Sci,
width=0.48\columnwidth,
height=4.0cm,
ybar,
bar width=4pt,
enlarge x limits=0.18,
ylabel={Performance (\%)},
xlabel={$\eta$},
symbolic x coords={0.1,0.8,1.0,1.2},
xtick=data,
ymin=25,ymax=85,
grid=major,
grid style={gray!20},
title={(a) Science},
title style={font=\scriptsize},
tick label style={font=\scriptsize},
label style={font=\scriptsize},
legend style={
draw=none,
font=\scriptsize,
legend columns=3,
at={(1.0,-0.35)},
anchor=north
}
]

\addplot[fill=blue!70]
coordinates{
(0.1,30.95)
(0.8,40.48)
(1.0,38.10)
(1.2,40.48)
};
\addlegendentry{Acc}

\addplot[fill=orange!80]
coordinates{
(0.1,50.66)
(0.8,54.27)
(1.0,53.06)
(1.2,53.75)
};
\addlegendentry{MRR}

\addplot[fill=green!70!black]
coordinates{
(0.1,80.80)
(0.8,73.84)
(1.0,70.28)
(1.2,76.67)
};
\addlegendentry{Wu\&P}

\end{axis}

\begin{axis}[
at={(Sci.east)},
anchor=west,
xshift=0.45cm,
width=0.48\columnwidth,
height=4.0cm,
ybar,
bar width=4pt,
enlarge x limits=0.18,
xlabel={$\eta$},
symbolic x coords={0.1,0.8,1.0,1.2},
xtick=data,
ymin=45,ymax=85,
grid=major,
grid style={gray!20},
title={(b) Environment},
title style={font=\scriptsize},
tick label style={font=\scriptsize},
label style={font=\scriptsize},
yticklabels={}
]

\addplot[fill=blue!70]
coordinates{
(0.1,50.00)
(0.8,61.54)
(1.0,50.00)
(1.2,57.69)
};

\addplot[fill=orange!80]
coordinates{
(0.1,62.76)
(0.8,68.05)
(1.0,62.21)
(1.2,67.73)
};

\addplot[fill=green!70!black]
coordinates{
(0.1,79.84)
(0.8,79.43)
(1.0,78.94)
(1.2,80.20)
};

\end{axis}

\end{tikzpicture}

\caption{Impact of the depth weight $\eta$ on DGTE-Quantum. The parameter $\eta$
balances the contribution of the hierarchy-aware depth term
$\tanh(s_q-s_p)$ with quantum fidelity. Moderate values provide the best
trade-off between semantic compatibility and hierarchical ordering.}
\label{fig:eta_ablation}
\end{figure}

The parameter $\eta$ controls the contribution of the proposed hierarchy-aware depth term
$\tanh(s_q-s_p)$ relative to the quantum fidelity score. To study its influence,
we evaluate DGTE-Quantum with $\eta\in\{0.1,0.8,1.0,1.2\}$ on the Science and
Environment datasets. Figure~\ref{fig:eta_ablation} shows that assigning a
moderate weight to the depth term consistently yields the best overall
performance. In particular, $\eta=0.8$ achieves the highest Accuracy and MRR on
both datasets, while larger values slightly overemphasize hierarchical ordering
at the expense of semantic compatibility. These results indicate that balancing
quantum fidelity with the proposed depth-aware ordering is crucial for optimal
performance.

\paragraph{Computational Efficiency.}
We compare inference-scoring latency and peak GPU memory under identical configurations, including input representations, batch size, data split, and numerical precision. On an NVIDIA H200 GPU, DGTE uses an inference batch size of 128 and achieves an inference-scoring latency of 6.88 s with 2.61 GB peak memory, compared with 31.74 s and 38.84 GB for QuanTaxo. The training configuration uses 576 sequences per step.

In an additional comparison, DGTE achieves 6.88 s inference-scoring latency and 2.61 GB peak memory, outperforming TaxoBell (10.1 s, 2.83 GB) and BoxTaxo (400.9 s, 2.84 GB) under the same evaluation configuration.
\section{Theoretical Analyses}

\subsection{Theoretical Analysis of DGTE-Hyperbolic}

\begin{theorem}[Monotonicity of the Hierarchy-Aware Compatibility Score]
Let the hierarchy-aware compatibility score between a candidate parent $p$ and a
query concept $q$ be

\begin{equation}
\begin{aligned}
S(p,q)=&
-\alpha d_{\mathbb{B}}(p,q)
+\beta\delta(p,q)
\\
&
-\gamma
\left(
\frac{\phi(p,q)}{\theta_p}
\right)^2
+\eta\tanh(s_q-s_p),
\end{aligned}
\label{eq:cone_score_monotonicity}
\end{equation}

where $\alpha,\beta,\gamma,\eta>0$, $d_{\mathbb B}(\cdot,\cdot)$ denotes the
hyperbolic distance in the Poincar\'e ball $\mathbb B_c^d$, $\delta(p,q)$ is the
directional alignment, $\phi(p,q)$ is the angular deviation from the learned
cone axis, $\theta_p$ is the learnable cone aperture, and $s_p,s_q$ denote the
learned depth scores.

Then the compatibility score satisfies the following monotonicity properties:

\begin{enumerate}
\item
$S(p,q)$ decreases monotonically as the hyperbolic distance
$d_{\mathbb B}(p,q)$ increases.

\item
$S(p,q)$ decreases monotonically as the angular deviation
$\phi(p,q)$ increases.

\item
$S(p,q)$ increases monotonically as the learned hierarchical depth difference
$(s_q-s_p)$ increases.
\end{enumerate}

\end{theorem}

\begin{proof}

Differentiating Eq.~(\ref{eq:cone_score_monotonicity}) with respect to the
hyperbolic distance gives

\[
\frac{\partial S}
{\partial d_{\mathbb B}}
=
-\alpha
<0.
\]

Hence the compatibility score decreases with increasing hyperbolic distance.

Similarly,

\[
\frac{\partial S}
{\partial\phi}
=
-\frac{2\gamma\phi}
{\theta_p^2}.
\]

Since $\gamma>0$ and $\theta_p>0$,

\[
\frac{\partial S}
{\partial\phi}
<0,
\qquad
(\phi>0),
\]

showing that concepts farther from the cone axis receive lower compatibility.

Finally,

\[
\frac{\partial S}
{\partial(s_q-s_p)}
=
\eta
\left(
1-\tanh^2(s_q-s_p)
\right).
\]

Since

\[
1-\tanh^2(x)
=
\operatorname{sech}^2(x)
>0,
\]

we obtain

\[
\frac{\partial S}
{\partial(s_q-s_p)}
>0.
\]

Therefore, the compatibility score increases as the learned parent--child depth
difference becomes larger.

\end{proof}

\begin{definition}[Angular coordinate and directional alignment]\label{def:phi-delta}
For $q\in\mathbb B_c^d$ and parent $p$ with learned axis $\mathbf a_p$, let
$\phi(p,q)\in[0,\pi]$ denote the angle in $T_p\mathbb B_c^d$ between the
geodesic direction from $p$ to $q$ and $\mathbf a_p$ (as in classical
hyperbolic entailment cones). Define the directional alignment as the
explicit, monotonically decreasing function of this angle,
\[
\delta(p,q) \;:=\; -\frac{\phi(p,q)}{\pi}.
\]
\end{definition}

\begin{theorem}[Adaptive Learnable Hyperbolic Cone]
Let $\alpha,\beta,\gamma,\eta,\theta_p>0$, and let
\begin{equation}
\begin{aligned}
S(p,q) = &-\alpha\, d_{\mathbb B}(p,q) + \beta\,\delta(p,q) \\
&- \gamma\left(\frac{\phi(p,q)}{\theta_p}\right)^{2}
+ \eta\tanh(s_q - s_p),
\end{aligned}
\label{eq:cone_score_theorem}
\end{equation}
For the $\phi,\delta$ as in Definition~\ref{def:phi-delta}. Fix $p$ and
$\tau\in\mathbb R$, and for any $q$ define
\[
\begin{aligned}
C(p,q) &= \eta\tanh(s_q-s_p)
          - \alpha\, d_{\mathbb B}(p,q) - \tau,\\
a &= \frac{\gamma}{\theta_p^{2}},
\qquad
b = \frac{\beta}{\pi}.
\end{aligned}
\]
Then, writing
\[
\Omega_\tau=\{q\in\mathbb B_c^d : S(p,q)\ge\tau\},
\]
\begin{equation}
\Omega_\tau =
\begin{cases}
\{q : \phi(p,q)\le \Theta(p,q)\}, & C(p,q)\ge 0,\\[4pt]
\varnothing \ \text{(restricted to that $q$)}, & C(p,q)< 0,
\end{cases}
\label{eq:omega-cases}
\end{equation}
where the effective aperture is given in two steps: first the discriminant,
\begin{equation}
D(p,q) \;=\; \frac{\beta^{2}}{\pi^{2}} + \frac{4\gamma}{\theta_p^{2}}\,C(p,q),
\label{eq:discriminant}
\end{equation}
then the aperture itself,
\begin{equation}
\Theta(p,q) \;=\; \frac{\theta_p^{2}}{2\gamma}
\left(\sqrt{D(p,q)} \;-\; \frac{\beta}{\pi}\right).
\label{eq:theta}
\end{equation}
Consequently $\Omega_\tau$ is, for each fixed $(d_{\mathbb B}(p,q), s_q-s_p)$
with $C(p,q)\ge0$, an angular sector about $\mathbf a_p$ of aperture
$\Theta(p,q)$ — an adaptive hyperbolic cone whose axis, aperture, and depth
dependence are jointly learned.
\end{theorem}

\begin{proof}
Fix $q$. By Definition~\ref{def:phi-delta}, $\delta(p,q)=-\phi(p,q)/\pi$, so
substituting into~\eqref{eq:cone_score_theorem}, the condition
$S(p,q)\ge\tau$ becomes
\[
-\alpha\, d_{\mathbb B}(p,q) - \frac{\beta}{\pi}\phi(p,q)
- \gamma\left(\frac{\phi(p,q)}{\theta_p}\right)^{2}
+ \eta\tanh(s_q-s_p) \;\ge\; \tau.
\]
Moving all $\phi$-independent terms into $C(p,q)$ and multiplying by $-1$
(reversing the inequality) gives a single inequality purely in
$\phi:=\phi(p,q)$:
\begin{equation}
\begin{aligned}
a\phi^{2} + b\phi - C(p,q) &\le 0, \\
a &= \frac{\gamma}{\theta_p^2}>0,
\qquad
b = \frac{\beta}{\pi}>0.
\end{aligned}
\label{eq:quadratic}
\end{equation}
This is an upward-opening quadratic in $\phi$ (since $a>0$), so its solution
set is either empty or a closed interval between its real roots, with
discriminant $D(p,q)=b^2+4aC(p,q)$ as in~\eqref{eq:discriminant}.

\textbf{Case $C(p,q)<0$.} At $\phi=0$, the left-hand side
of~\eqref{eq:quadratic} equals $-C(p,q)>0$, violating the inequality. Since
$a,b>0$, the quadratic is strictly increasing for all $\phi\ge0$ (its vertex
sits at $\phi=-b/2a<0$), so it stays positive on all of $\phi\ge0$. Hence no
$q$ with $C(p,q)<0$ lies in $\Omega_\tau$.

\textbf{Case $C(p,q)\ge0$.} Then $D(p,q)\ge b^2\ge0$, so both roots of
\eqref{eq:quadratic} are real:
\[
\phi_{-} = \frac{-b-\sqrt{D(p,q)}}{2a}, \qquad
\phi_{+} = \frac{-b+\sqrt{D(p,q)}}{2a}.
\]
Since $b,\sqrt{D(p,q)}\ge0$, we have $\phi_-\le0$; and $\phi_+\ge0$ exactly
because $D(p,q)-b^2 = 4aC(p,q)\ge0$ implies $\sqrt{D(p,q)}\ge b$. The
quadratic is $\le0$ precisely on $[\phi_-,\phi_+]$; intersecting with the
admissible range $\phi\in[0,\pi]$ gives $\phi\in[0,\phi_+]$. Hence
\[
S(p,q)\ge\tau \iff \phi(p,q)\le\phi_+ = \Theta(p,q),
\]
matching~\eqref{eq:theta}.

Combining both cases proves~\eqref{eq:omega-cases}. By
Definition~\ref{def:phi-delta}, $\phi(p,q)\le\Theta(p,q)$ describes an
angular sector of half-aperture $\Theta(p,q)$ about the fixed axis
$\mathbf a_p$; since $\Theta(p,q)$ varies with $d_{\mathbb B}(p,q)$ and
$s_q-s_p$ — both computed from parameters ($\mathbf a_p,\theta_p$, the
curvature $c$ implicit in $d_{\mathbb B}$, and depth heads $s_p,s_q$)
optimized jointly during training — $\Omega_\tau$ is a jointly learned,
adaptive hyperbolic cone. 
\end{proof}
\begin{figure}[t]
\centering
\begin{tikzpicture}[>=stealth,scale=0.95]

\begin{scope}
  \fill (0,0) circle (2pt);
  \node[left] at (0,0) {$p$};

  \draw[->,thick,blue] (0,0) -- (3.1,0) node[right] {$\mathbf a_p$};

  \draw[thick,red] (0,0) -- (2.8,1.15);
  \draw[thick,red] (0,0) -- (2.8,-1.15);
  \fill[red!10] (0,0) -- (2.8,1.15) arc[start angle=22,end angle=-22,radius=3] -- cycle;

  \draw[->] (0.8,0) arc(0:22:0.8);
  \node at (1.15,0.35) {$\theta_p$};

  \fill[green!70!black] (2.0,0.35) circle (2pt);
  \node[right] at (2.0,0.35) {$q_1$};

  \fill[gray] (2.15,1.55) circle (2pt);
  \node[right] at (2.15,1.55) {$q_2$};

  \draw[dashed] (0,0) -- (2.0,0.35);
  \draw[->] (1.4,0) arc(0:10:1.4);
  \node at (1.7,0.18) {$\phi$};

  \node at (1.6,-1.6) {\small\textbf{(a) Learnable cone geometry}};
\end{scope}

\begin{scope}[xshift=6.5cm]
  \draw[->,thick] (0,3.6) -- (0,-0.2);
  \node[above] at (0,3.65) {Root};
  \node[right] at (0,-0.1) {\scriptsize Increasing depth};

  \fill (0,2.1) circle (2pt);
  \node[right] at (0,2.1) {$p,\;s_p$};

  \fill[green!70!black] (0,0.3) circle (2pt);
  \node[right] at (0,0.3) {$q_1,\;s_{q_1}$};

  \fill[gray] (1.3,3.4) circle (2pt);
  \node[right] at (1.3,3.4) {$q_2,\;s_{q_2}$};

  \draw[green!60!black,->,thick] (0,2.0) -- (0,0.45);
  \node[left,green!60!black] at (-0.05,1.2) {$s_{q_1}\gg s_p$};

  \draw[gray,->,thick] (1.15,3.3) -- (0.1,2.18);
  \node[right,gray] at (1.75,3.00) {$s_{q_2}\ll s_p$};

  \node at (0.8,-1.6) {\small\textbf{(b) Learnable depth ordering}};
\end{scope}

\node at (3.6,-2.6) {\Large$\Downarrow$};
\node[draw, rounded corners, fill=blue!5, inner sep=5pt, align=center] at (3.6,-3.9)
  {$\displaystyle S(p,q) = S_{\rm geo}(p,q) + \eta\tanh(s_q-s_p)$};
\end{tikzpicture}
\caption{Illustration of the proposed hierarchy-aware compatibility score.
(a) The learnable hyperbolic cone geometry defines a geometric compatibility
region through the learned cone axis $\mathbf a_p$, aperture $\theta_p$, and
angular deviation $\phi$. (b) The proposed learnable depth head predicts a
scalar depth for each concept and explicitly models parent--child ordering
using the relative depth difference $(s_q-s_p)$. The final compatibility
score jointly combines geometric compatibility and hierarchical depth
ordering.}
\label{fig:cone_depth}
\end{figure}
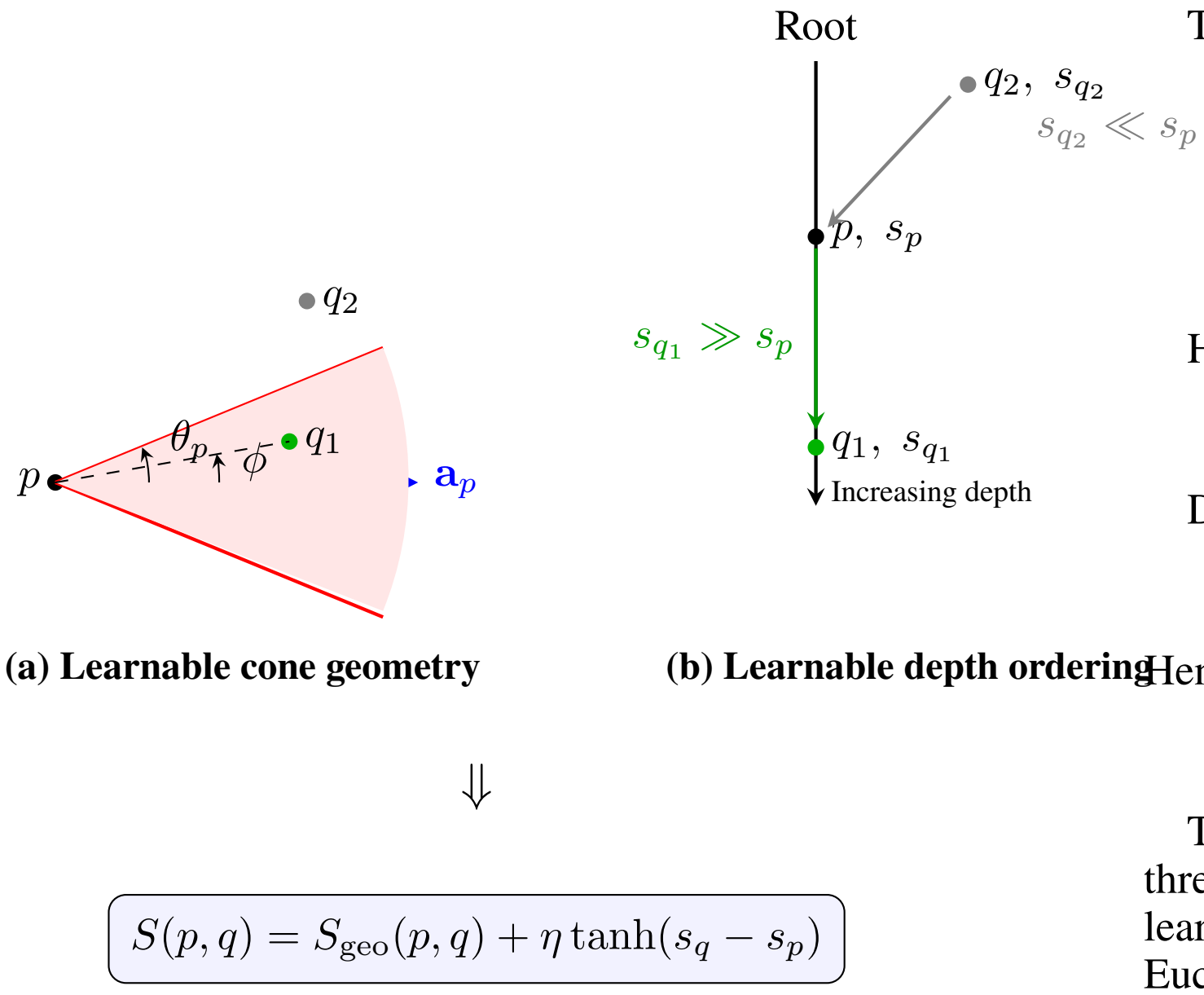
\section{Theoretical Analysis of DGTE-Euclidean}

\begin{theorem}[Adaptive Euclidean Cone Geometry]
Let the hierarchy-aware Euclidean compatibility score between a candidate parent
$p$ and a query concept $q$ be

\begin{equation}
\begin{aligned}
S(p,q)=&
-\alpha d_{\mathbb E}(p,q)
+\beta\,\mathrm{ReLU}(\delta(p,q))^{3}
\\
&
-\gamma
\left(
\frac{\phi(p,q)}{\theta_p}
\right)^2
+\eta\tanh(s_q-s_p)
+\zeta\cos(\theta_p),
\end{aligned}
\label{eq:euclidean_cone_score}
\end{equation}

where $d_{\mathbb E}(p,q)=\|\mathbf{x}_p-\mathbf{x}_q\|_2$ denotes the
Euclidean distance, $\delta(p,q)$ is the directional alignment between the
learned cone axis and the parent--child direction, $\phi(p,q)$ is the angular
deviation from the learned cone axis, $\theta_p$ is the learnable cone
aperture, and $s_p,s_q$ denote the learned depth scores.

Then every threshold

\[
\Omega_\tau=
\left\{
q\in\mathbb R^d:
S(p,q)\ge\tau
\right\}
\]

defines an adaptive Euclidean cone centered on the learned cone axis.

\end{theorem}

\begin{proof}

Suppose

\[
S(p,q)\ge\tau.
\]

Substituting Eq.~(\ref{eq:euclidean_cone_score}) gives

\begin{equation}
\begin{aligned}
&
-\alpha d_{\mathbb E}
+\beta\mathrm{ReLU}(\delta)^3
\\
&
-\gamma
\left(
\frac{\phi}{\theta_p}
\right)^2
+\eta\tanh(s_q-s_p)
+\zeta\cos(\theta_p)
\ge
\tau.
\end{aligned}
\end{equation}

Rearranging,

\begin{equation}
\begin{aligned}
\gamma
\left(
\frac{\phi}{\theta_p}
\right)^2
\le&
-\tau
-\alpha d_{\mathbb E}
\\
&
+\beta\mathrm{ReLU}(\delta)^3
+\eta\tanh(s_q-s_p)
\\
&
+\zeta\cos(\theta_p).
\end{aligned}
\end{equation}

Therefore,

\begin{equation}
\begin{aligned}
A
=&\;
\frac{
-\tau
-\alpha d_{\mathbb E}
+\beta\mathrm{ReLU}(\delta)^3
}{\gamma}
\\
&
+
\frac{
\eta\tanh(s_q-s_p)
+\zeta\cos(\theta_p)
}{\gamma}.
\end{aligned}
\label{eq:euclidean_aux}
\end{equation}

Hence,

\begin{equation}
\phi
\le
\theta_p\sqrt{A}.
\end{equation}

Define the effective cone aperture as

\begin{equation}
\Theta
=
\theta_p\sqrt{A}.
\end{equation}
Hence,

\[
S(p,q)\ge\tau
\iff
\phi(p,q)\le\Theta.
\]

Thus, every concept whose compatibility exceeds the threshold lies inside a
bounded angular region around the learned cone axis. The effective aperture
$\Theta$ depends on the Euclidean distance, directional alignment,
hierarchical depth difference, and the learnable cone aperture, allowing the
cone geometry to adapt during training. Since the cone axis, aperture,
curvature factor, and depth scores are jointly optimized, the compatibility
region is not fixed analytically but learned from the taxonomy. Therefore,

\[
\Omega_\tau=
\left\{
q\in\mathbb R^d:
S(p,q)\ge\tau
\right\}
\]

forms an adaptive learnable Euclidean cone.

\end{proof}

\section{Theoretical Analysis of DGTE-Quantum}

\begin{theorem}[Hierarchy-Aware Quantum Compatibility]
Let the compatibility score between a candidate parent $p$ and a query concept
$q$ be

\begin{equation}
S(p,q)
=
F(\rho_p,\rho_q)^\lambda
+
\eta\tanh(s_q-s_p),
\label{eq:quantum_score_theorem}
\end{equation}

where $F(\rho_p,\rho_q)$ denotes the quantum fidelity between density matrices
$\rho_p$ and $\rho_q$, $\lambda>0$ is the fidelity exponent, and
$s_p,s_q$ are the learned depth scores.

Then

\begin{enumerate}
\item $S(p,q)$ is monotonically increasing with quantum fidelity.
\item $S(p,q)$ is monotonically increasing with the learned depth difference
$(s_q-s_p)$.
\item Consequently, the compatibility function becomes asymmetric and explicitly
models hierarchical directionality.
\end{enumerate}

\end{theorem}

\begin{proof}

Since

\[
0\le
F(\rho_p,\rho_q)
\le1,
\]

the derivative of Eq.~(\ref{eq:quantum_score_theorem}) with respect to fidelity
is

\[
\frac{\partial S}{\partial F}
=
\lambda
F^{\lambda-1}.
\]

Because $\lambda>0$ and
$F\ge0$,

\[
\frac{\partial S}{\partial F}>0,
\]

showing that larger semantic similarity always increases the compatibility
score.

Next,

\[
\frac{\partial S}
{\partial(s_q-s_p)}
=
\eta
\left(
1-\tanh^2(s_q-s_p)
\right).
\]

Using

\[
1-\tanh^2(x)
=
\operatorname{sech}^2(x)
>0,
\]

we obtain

\[
\frac{\partial S}
{\partial(s_q-s_p)}
>0.
\]

Therefore, for two concept pairs having identical quantum fidelity,

\[
F(\rho_p,\rho_q)
=
F(\rho_{p'},\rho_{q'}),
\]

their scores satisfy

\[
S(p,q)-S(p',q')
=
\eta
\left[
\tanh(s_q-s_p)
-
\tanh(s_{q'}-s_{p'})
\right].
\]

Hence, the compatibility score depends not only on semantic similarity but also
on the relative hierarchical depth between parent and child concepts.

Since

\[
F(\rho_p,\rho_q)
=
F(\rho_q,\rho_p),
\]

quantum fidelity alone is symmetric,

\[
F(\rho_p,\rho_q)
=
F(\rho_q,\rho_p).
\]

However,

\[
\tanh(s_q-s_p)
\neq
\tanh(s_p-s_q),
\]

because

\[
\tanh(s_p-s_q)
=
-\tanh(s_q-s_p).
\]

Consequently,

\[
S(p,q)
\neq
S(q,p),
\]

except in the degenerate case where
$s_p=s_q$.

Therefore, the proposed compatibility function transforms symmetric quantum
fidelity into an asymmetric hierarchy-aware scoring function through the
learnable depth term, enabling explicit modeling of parent--child
directionality.
\end{proof}

\section{Additional Ablation Studies}

\subsection{Ablation Study of DGTE-Quantum on MeSH and WordNet}
Table~\ref{tab:ablation_quantum} presents the ablation study of DGTE-Quantum on the MeSH and WordNet datasets across three independent data splits. The complete DGTE-Quantum model consistently achieves the best performance on all evaluation metrics, demonstrating the effectiveness of jointly modeling quantum fidelity and the proposed hierarchy-aware depth head. Removing the quantum fidelity component causes performance to collapse on both datasets (e.g., MeSH Acc: $39.1 \rightarrow 0.1$, WordNet Acc: $57.0 \rightarrow 1.2$), highlighting that quantum fidelity serves as the primary semantic compatibility measure for taxonomy expansion. In contrast, removing the depth head leads to a consistent degradation across all metrics (e.g., MeSH Acc: $39.1 \rightarrow 33.6$, WordNet Acc: $57.0 \rightarrow 40.2$), indicating that semantic compatibility alone is insufficient to accurately capture hierarchical organization. The relatively small standard deviations across the three splits further demonstrate the robustness and stability of the proposed approach. Overall, these results confirm that quantum fidelity and the hierarchy-aware depth head provide complementary benefits, with fidelity capturing semantic compatibility and the depth head explicitly modeling hierarchical directionality, resulting in substantially improved taxonomy expansion performance.
\begin{table*}[t]
\centering
\caption{Ablation study of DGTE-Quantum on the MeSH and WordNet datasets. Results are reported for each of the three data splits together with the mean and standard deviation over the splits.}
\label{tab:ablation_quantum}

\setlength{\tabcolsep}{8pt}
\renewcommand{\arraystretch}{0.95}

\small
\begin{tabular}{llccccc}
\toprule
Dataset & Model & Metric & Split 1 & Split 2 & Split 3 & Mean\textsuperscript{Std} \\
\midrule

\multirow{9}{*}{MeSH}
& \multirow{3}{*}{DGTE-Quantum}
& Acc & \textbf{38.7} & \textbf{39.6} & \textbf{39.2} & \textbf{39.1}\textsuperscript{\textbf{0.4}} \\
&& MRR & \textbf{43.5} & \textbf{44.5} & \textbf{43.7} & \textbf{43.9}\textsuperscript{\textbf{0.5}} \\
&& R@1 & \textbf{30.3} & \textbf{31.0} & \textbf{31.0} & \textbf{30.8}\textsuperscript{\textbf{0.4}} \\

\cmidrule(lr){2-7}

& \multirow{3}{*}{w/o Fidelity}
& Acc & 0.3 & 0.0 & 0.0 & 0.1\textsuperscript{0.2} \\
&& MRR & 1.0 & 0.6 & 0.5 & 0.7\textsuperscript{0.2} \\
&& R@1 & 0.4 & 0.0 & 0.0 & 0.1\textsuperscript{0.2} \\

\cmidrule(lr){2-7}

& \multirow{3}{*}{w/o Depth}
& Acc & 33.8 & 34.9 & 32.3 & 33.6\textsuperscript{1.3} \\
&& MRR & 41.3 & 41.8 & 39.8 & 41.0\textsuperscript{1.0} \\
&& R@1 & 26.5 & 27.3 & 25.5 & 26.4\textsuperscript{0.9} \\

\midrule

\multirow{9}{*}{WordNet}
& \multirow{3}{*}{DGTE-Quantum}
& Acc & \textbf{54.1} & \textbf{57.0} & \textbf{60.0} & \textbf{57.0}\textsuperscript{\textbf{2.9}} \\
&& MRR & \textbf{65.1} & \textbf{69.3} & \textbf{71.0} & \textbf{68.5}\textsuperscript{\textbf{3.0}} \\
&& R@1 & \textbf{58.0} & \textbf{59.6} & \textbf{59.7} & \textbf{59.1}\textsuperscript{\textbf{1.0}} \\

\cmidrule(lr){2-7}

& \multirow{3}{*}{w/o Fidelity}
& Acc & 1.7 & 0.9 & 0.9 & 1.2\textsuperscript{0.5} \\
&& MRR & 3.7 & 2.7 & 2.7 & 3.0\textsuperscript{0.6} \\
&& R@1 & 1.7 & 0.9 & 0.9 & 1.2\textsuperscript{0.5} \\

\cmidrule(lr){2-7}

& \multirow{3}{*}{w/o Depth}
& Acc & 42.2 & 38.3 & 40.3 & 40.2\textsuperscript{2.0} \\
&& MRR & 58.7 & 57.7 & 58.6 & 58.3\textsuperscript{0.5} \\
&& R@1 & 42.0 & 38.3 & 40.4 & 40.2\textsuperscript{1.9} \\

\bottomrule
\end{tabular}

\normalsize
\end{table*}

\subsection{Ablation Study of DGTE-Hyperbolic on Wordnet dataset}

Table~\ref{tab:hyper_ablation_2} presents an ablation study of DGTE-Hyperbolic on the WordNet dataset across three data splits to quantify the contribution of each geometric component. Removing the hyperbolic proximity term ($\mathbf{P}$) consistently degrades all evaluation metrics, indicating that preserving semantic proximity in hyperbolic space is fundamental for accurate taxonomy expansion. Similarly, excluding the curvature-aware directional consistency ($\mathbf{D}$) reduces performance, demonstrating the importance of modeling hierarchy-aware semantic directions. The largest performance drop is observed when removing cone containment ($\mathbf{C}$), confirming that the cone geometry provides the primary mechanism for modeling hierarchical inclusion relationships. Finally, removing the hierarchical depth ordering ($\mathbf{H}$) also results in a noticeable degradation, showing that explicit depth supervision complements the geometric constraints by preserving hierarchical ordering. Overall, the complete DGTE-Hyperbolic model consistently achieves the best performance across all three splits and exhibits stable performance, demonstrating that the proposed geometric components provide complementary benefits for taxonomy expansion.
\begin{figure*}[t]
    \centering
    \begin{subfigure}{0.32\textwidth}
        \centering
        \includegraphics[width=\linewidth]{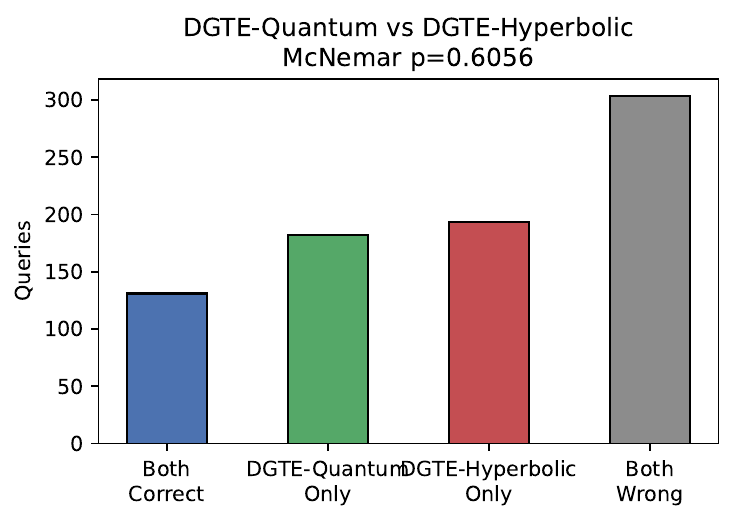}
        \caption{\textbf{DGTE-Quantum vs. DGTE-Hyperbolic}}
        \label{fig:mcnemar_quantum_hyperbolic}
    \end{subfigure}
    \hfill
    \begin{subfigure}{0.32\textwidth}
        \centering
        \includegraphics[width=\linewidth]{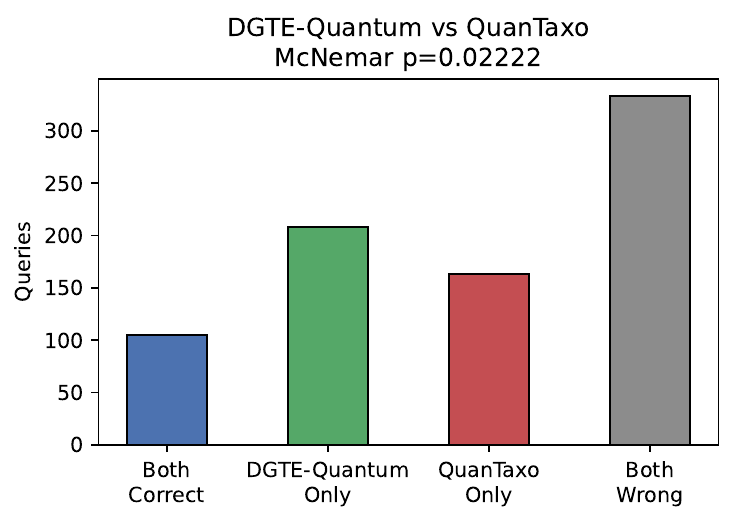}
        \caption{\textbf{DGTE-Quantum vs. QuanTaxo}}
        \label{fig:mcnemar_quantum_quantaxo}
    \end{subfigure}
    \hfill
    \begin{subfigure}{0.32\textwidth}
        \centering
        \includegraphics[width=\linewidth]{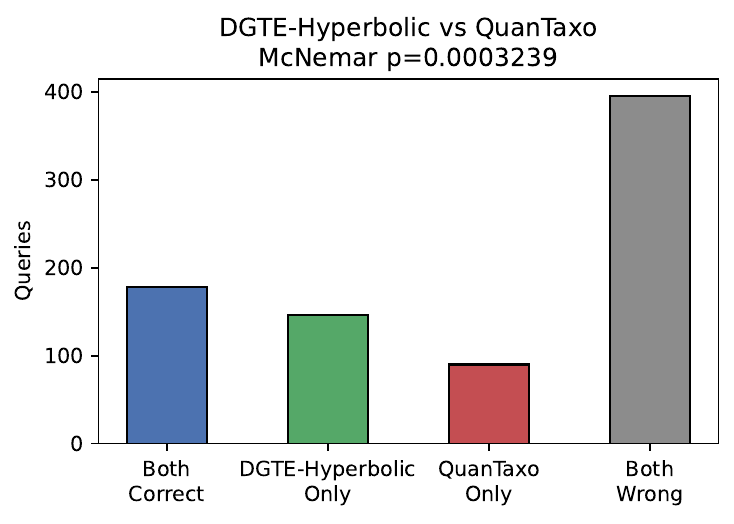}
        \caption{\textbf{DGTE-Hyperbolic vs. QuanTaxo}}
        \label{fig:mcnemar_hyperbolic_quantaxo}
    \end{subfigure}
    \caption{McNemar contingency plots comparing DGTE-Quantum, DGTE-Hyperbolic, and QuanTaxo. Each plot reports the numbers of queries correctly answered by both models, uniquely answered by one model, and jointly misclassified. The exact McNemar test is performed on the discordant predictions to assess statistical significance.}
    \label{fig:mcnemar}
\end{figure*}
\begin{table}[t]
\centering
\scriptsize
\setlength{\tabcolsep}{3pt}
\caption{Ablation study of \textbf{DGTE-Hyperbolic} on the WordNet dataset over three data splits. $\mathbf{P}$ denotes hyperbolic proximity, $\mathbf{D}$ denotes curvature-aware directional consistency, $\mathbf{C}$ denotes cone containment, and $\mathbf{H}$ denotes hierarchical depth ordering.}
\label{tab:hyper_ablation_2}

\begin{tabular}{llccccc}
\toprule
\textbf{Configuration} & \textbf{Metric} & \textbf{S1} & \textbf{S2} & \textbf{S3} & \textbf{Mean} & \textbf{Std} \\
\midrule

\multirow{3}{*}{\textbf{DGTE-Hyperbolic}}
& Acc & \textbf{50.00} & \textbf{47.39} & \textbf{60.00} & \textbf{52.46} & \textbf{6.66} \\
& MRR & \textbf{63.02} & \textbf{61.19} & \textbf{71.02} & \textbf{64.79} & \textbf{4.75} \\
& R@1 & \textbf{49.78} & \textbf{47.39} & \textbf{59.74} & \textbf{52.30} & \textbf{6.55} \\

\midrule

\multirow{3}{*}{w/o $\mathbf{P}$}
& Acc & 49.05 & 46.91 & 53.91 & 49.96 & 3.59 \\
& MRR & 62.61 & 60.40 & 65.78 & 62.93 & 2.70 \\
& R@1 & 48.81 & 46.68 & 53.68 & 49.72 & 3.59 \\

\midrule

\multirow{3}{*}{w/o $\mathbf{D}$}
& Acc & 48.70 & 47.17 & 56.52 & 50.80 & 5.02 \\
& MRR & 62.25 & 61.53 & 68.29 & 64.02 & 3.71 \\
& R@1 & 48.48 & 47.17 & 56.28 & 50.64 & 4.93 \\

\midrule

\multirow{3}{*}{w/o $\mathbf{C}$}
& Acc & 47.83 & 47.24 & 48.92 & 48.00 & 0.85 \\
& MRR & 61.07 & 60.58 & 63.63 & 61.76 & 1.64 \\
& R@1 & 47.62 & 47.24 & 48.92 & 47.93 & 0.88 \\

\midrule

\multirow{3}{*}{w/o $\mathbf{H}$}
& Acc & 49.17 & 46.52 & 55.65 & 50.45 & 4.70 \\
& MRR & 64.49 & 59.17 & 68.58 & 64.08 & 4.72 \\
& R@1 & 48.95 & 46.52 & 55.41 & 50.29 & 4.59 \\

\bottomrule
\end{tabular}
\end{table}

\section{Case Study}

We analyze \textbf{115 common test queries} from the MeSH dataset to compare DGTE-Quantum and DGTE-Hyperbolic. Both models correctly rank the gold parent within the top-3 for \textbf{59 queries (51\%)}, while DGTE-Quantum performs better on \textbf{20 queries (17\%)} and DGTE-Hyperbolic on \textbf{24 queries (21\%)}. DGTE-Quantum is more effective for \emph{semantically abstract or cross-domain} relationships, such as \emph{body packing} $\rightarrow$ \emph{crime} (rank 6 vs.\ 52) and \emph{nutrition policy} $\rightarrow$ \emph{health policy} (rank 16 vs.\ 79), where lexical similarity is weak. In contrast, DGTE-Hyperbolic excels at \emph{structurally precise} hierarchical relationships, including \emph{stress fibers} $\rightarrow$ \emph{actin cytoskeleton} (rank 1 vs.\ 830) and \emph{electric impedance} $\rightarrow$ \emph{electric conductivity} (rank 1 vs.\ 24).

Interestingly, the two models exhibit complementary confusion patterns. DGTE-Quantum occasionally confuses concepts requiring precise structural placement within the taxonomy, whereas DGTE-Hyperbolic is more susceptible to lexical similarity, often assigning semantically related but structurally incorrect parents. These observations highlight the complementary strengths of semantic reasoning in DGTE-Quantum and hierarchy-aware modeling in DGTE-Hyperbolic.

\section{Statistical Significance Analysis on MeSH Dataset}

We evaluate whether the observed performance differences between DGTE-Quantum, DGTE-Hyperbolic, and QuanTaxo are statistically significant using the exact McNemar test. Unlike aggregate evaluation metrics, McNemar's test compares paired binary outcomes for the same set of test queries, making it particularly suitable for evaluating taxonomy expansion models. For each query, a binary outcome is recorded based on whether the correct parent is ranked at the first position. The test is then performed on the discordant predictions of two competing models to determine whether one model significantly outperforms the other. We use the exact implementation provided by the \texttt{statsmodels} library, which computes the corresponding $p$-value without relying on asymptotic approximations.

Figure~\ref{fig:mcnemar} visualizes the contingency counts for each pairwise comparison between DGTE-Quantum, DGTE-Hyperbolic, and QuanTaxo. The bars indicate the numbers of queries correctly predicted by both models, uniquely predicted by each model, and jointly misclassified. These visualizations, together with the corresponding McNemar test results, demonstrate whether the observed performance improvements are statistically significant rather than arising from random variation.
\bibliography{references}

@inproceedings{bansal-etal-2014-structured,
    title = "Structured Learning for Taxonomy Induction with Belief Propagation",
    author = "Bansal, Mohit  and
      Burkett, David  and
      de Melo, Gerard  and
      Klein, Dan",
    editor = "Toutanova, Kristina  and
      Wu, Hua",
    booktitle = "Proceedings of the 52nd Annual Meeting of the Association for Computational Linguistics (Volume 1: Long Papers)",
    month = jun,
    year = "2014",
    address = "Baltimore, Maryland",
    publisher = "Association for Computational Linguistics",
    url = "https://aclanthology.org/P14-1098/",
    doi = "10.3115/v1/P14-1098",
    pages = "1041--1051"
}

@inproceedings{10.1145/2740908.2742839,
author = {Sinha, Arnab and Shen, Zhihong and Song, Yang and Ma, Hao and Eide, Darrin and Hsu, Bo-June (Paul) and Wang, Kuansan},
title = {An Overview of Microsoft Academic Service (MAS) and Applications},
year = {2015},
isbn = {9781450334730},
publisher = {Association for Computing Machinery},
address = {New York, NY, USA},
url = {https://doi.org/10.1145/2740908.2742839},
doi = {10.1145/2740908.2742839},
booktitle = {Proceedings of the 24th International Conference on World Wide Web},
pages = {243–246},
numpages = {4},
location = {Florence, Italy},
series = {WWW '15 Companion}
}

@article{article,
author = {Lipscomb, Carolyn},
year = {2000},
month = {08},
pages = {265-6},
title = {Medical subject headings (MeSH)},
volume = {88},
journal = {Bulletin of the Medical Library Association}
}

@inproceedings{bordea-etal-2015-semeval,
    title = "{S}em{E}val-2015 Task 17: Taxonomy Extraction Evaluation ({TE}x{E}val)",
    author = "Bordea, Georgeta  and
      Buitelaar, Paul  and
      Faralli, Stefano  and
      Navigli, Roberto",
    editor = "Nakov, Preslav  and
      Zesch, Torsten  and
      Cer, Daniel  and
      Jurgens, David",
    booktitle = "Proceedings of the 9th International Workshop on Semantic Evaluation ({S}em{E}val 2015)",
    month = jun,
    year = "2015",
    address = "Denver, Colorado",
    publisher = "Association for Computational Linguistics",
    url = "https://aclanthology.org/S15-2151/",
    doi = "10.18653/v1/S15-2151",
    pages = "902--910"
}

@inproceedings{10.1145/1772690.1772792,
author = {Yin, Xiaoxin and Shah, Sarthak},
title = {Building taxonomy of web search intents for name entity queries},
year = {2010},
isbn = {9781605587998},
publisher = {Association for Computing Machinery},
address = {New York, NY, USA},
url = {https://doi.org/10.1145/1772690.1772792},
doi = {10.1145/1772690.1772792},

booktitle = {Proceedings of the 19th International Conference on World Wide Web},
pages = {1001–1010},
numpages = {10},
location = {Raleigh, North Carolina, USA},
series = {WWW '10}
}

@inproceedings{10.1145/3292500.3330727,
author = {Liu, Bang and Guo, Weidong and Niu, Di and Wang, Chaoyue and Xu, Shunnan and Lin, Jinghong and Lai, Kunfeng and Xu, Yu},
title = {A User-Centered Concept Mining System for Query and Document Understanding at Tencent},
year = {2019},
isbn = {9781450362016},
publisher = {Association for Computing Machinery},
address = {New York, NY, USA},
url = {https://doi.org/10.1145/3292500.3330727},
doi = {10.1145/3292500.3330727},
booktitle = {Proceedings of the 25th ACM SIGKDD International Conference on Knowledge Discovery \& Data Mining},
pages = {1831–1841},
numpages = {11},
location = {Anchorage, AK, USA},
series = {KDD '19}
}

@inproceedings{10.1145/3485447.3511935,
author = {Jiang, Minhao and Song, Xiangchen and Zhang, Jieyu and Han, Jiawei},
title = {TaxoEnrich: Self-Supervised Taxonomy Completion via Structure-Semantic Representations},
year = {2022},
isbn = {9781450390965},
publisher = {Association for Computing Machinery},
address = {New York, NY, USA},
url = {https://doi.org/10.1145/3485447.3511935},
doi = {10.1145/3485447.3511935},
booktitle = {Proceedings of the ACM Web Conference 2022},
pages = {925–934},
numpages = {10},
location = {Virtual Event, Lyon, France},
series = {WWW '22}
}

@inproceedings{10.1145/3366423.3380132,
author = {Shen, Jiaming and Shen, Zhihong and Xiong, Chenyan and Wang, Chi and Wang, Kuansan and Han, Jiawei},
title = {TaxoExpan: Self-supervised Taxonomy Expansion with Position-Enhanced Graph Neural Network},
year = {2020},
isbn = {9781450370233},
publisher = {Association for Computing Machinery},
address = {New York, NY, USA},
url = {https://doi.org/10.1145/3366423.3380132},
doi = {10.1145/3366423.3380132},

booktitle = {Proceedings of The Web Conference 2020},
pages = {486–497},
numpages = {12},
location = {Taipei, Taiwan},
series = {WWW '20}
}

@inproceedings{liu-etal-2021-temp,
    title = "{TEMP}: Taxonomy Expansion with Dynamic Margin Loss through Taxonomy-Paths",
    author = "Liu, Zichen  and
      Xu, Hongyuan  and
      Wen, Yanlong  and
      Jiang, Ning  and
      Wu, HaiYing  and
      Yuan, Xiaojie",
    editor = "Moens, Marie-Francine  and
      Huang, Xuanjing  and
      Specia, Lucia  and
      Yih, Scott Wen-tau",
    booktitle = "Proceedings of the 2021 Conference on Empirical Methods in Natural Language Processing",
    month = nov,
    year = "2021",
    address = "Online and Punta Cana, Dominican Republic",
    publisher = "Association for Computational Linguistics",
    url = "https://aclanthology.org/2021.emnlp-main.313/",
    doi = "10.18653/v1/2021.emnlp-main.313",
    pages = "3854--3863",

}

@inproceedings{ijcai2022p615,
  title     = {TaxoPrompt: A Prompt-based Generation Method with Taxonomic Context for Self-Supervised Taxonomy Expansion},
  author    = {Xu, Hongyuan and Chen, Yunong and Liu, Zichen and Wen, Yanlong and Yuan, Xiaojie},
  booktitle = {Proceedings of the Thirty-First International Joint Conference on
               Artificial Intelligence, {IJCAI-22}},
  publisher = {International Joint Conferences on Artificial Intelligence Organization},
  editor    = {Lud De Raedt},
  pages     = {4432--4438},
  year      = {2022},
  month     = {7},
  note      = {Main Track},
  doi       = {10.24963/ijcai.2022/615},
  url       = {https://doi.org/10.24963/ijcai.2022/615},
}

@inproceedings{ijcai2024p934,
  title     = {A Single Vector Is Not Enough: Taxonomy Expansion via Box Embeddings (Extended Abstract)},
  author    = {Jiang, Song and Yao, Qiyue and Wang, Qifan and Sun, Yizhou},
  booktitle = {Proceedings of the Thirty-Third International Joint Conference on
               Artificial Intelligence, {IJCAI-24}},
  publisher = {International Joint Conferences on Artificial Intelligence Organization},
  editor    = {Kate Larson},
  pages     = {8421--8426},
  year      = {2024},
  month     = {8},
  note      = {Sister Conferences Best Papers},
  doi       = {10.24963/ijcai.2024/934},
  url       = {https://doi.org/10.24963/ijcai.2024/934},
}

@inproceedings{Yu_2020, series={KDD ’20},
   title={STEAM: Self-Supervised Taxonomy Expansion with Mini-Paths},
   url={http://dx.doi.org/10.1145/3394486.3403145},
   DOI={10.1145/3394486.3403145},
   booktitle={Proceedings of the 26th ACM SIGKDD International Conference on Knowledge Discovery \& Data Mining},
   publisher={ACM},
   author={Yu, Yue and Li, Yinghao and Shen, Jiaming and Feng, Hao and Sun, Jimeng and Zhang, Chao},
   year={2020},
   month=aug, pages={1026–1035},
   collection={KDD ’20} }

@inproceedings{10.1145/3366423.3380271,
author = {Manzoor, Emaad and Li, Rui and Shrouty, Dhananjay and Leskovec, Jure},
title = {Expanding Taxonomies with Implicit Edge Semantics},
year = {2020},
isbn = {9781450370233},
publisher = {Association for Computing Machinery},
address = {New York, NY, USA},
url = {https://doi.org/10.1145/3366423.3380271},
doi = {10.1145/3366423.3380271},
booktitle = {Proceedings of The Web Conference 2020},
pages = {2044–2054},
numpages = {11},
location = {Taipei, Taiwan},
series = {WWW '20}
}

@inproceedings{mishra2026taxobell,
  title={Taxobell: Gaussian box embeddings for self-supervised taxonomy expansion},
  author={Mishra, Sahil and Srinivasan, Srinitish and Bedathur, Srikanta and Chakraborty, Tanmoy},
  booktitle={Proceedings of the ACM Web Conference 2026},
  pages={4326--4337},
  year={2026}
}

@inproceedings{mishra2026quantaxo,
  title={Quantaxo: A quantum approach to self-supervised taxonomy expansion},
  author={Mishra, Sahil and Patni, Avi and Chatterjee, Niladri and Chakraborty, Tanmoy},
  booktitle={Proceedings of the AAAI Conference on Artificial Intelligence},
  volume={40},
  number={38},
  pages={32501--32509},
  year={2026}
}

@inproceedings{wu-palmer-1994-verb,
    title = "Verb Semantics and Lexical Selection",
    author = "Wu, Zhibiao  and
      Palmer, Martha",
    booktitle = "32nd Annual Meeting of the Association for Computational Linguistics",
    month = jun,
    year = "1994",
    address = "Las Cruces, New Mexico, USA",
    publisher = "Association for Computational Linguistics",
    url = "https://aclanthology.org/P94-1019/",
    doi = "10.3115/981732.981751",
    pages = "133--138"
}

@inproceedings{devlin-etal-2019-bert,
    title = "{BERT}: Pre-training of Deep Bidirectional Transformers for Language Understanding",
    author = "Devlin, Jacob  and
      Chang, Ming-Wei  and
      Lee, Kenton  and
      Toutanova, Kristina",
    editor = "Burstein, Jill  and
      Doran, Christy  and
      Solorio, Thamar",
    booktitle = "Proceedings of the 2019 Conference of the North {A}merican Chapter of the Association for Computational Linguistics: Human Language Technologies, Volume 1 (Long and Short Papers)",
    month = jun,
    year = "2019",
    address = "Minneapolis, Minnesota",
    publisher = "Association for Computational Linguistics",
    url = "https://aclanthology.org/N19-1423/",
    doi = "10.18653/v1/N19-1423",
    pages = "4171--4186",
    
}

@inproceedings{zhang2021tmn,
	Author = {Zhang, Jieyu and Song, Xiangchen and Zeng, Ying and Chen, Jiaze and Shen, Jiaming and Mao, Yuning and Li, Lei},
	Booktitle = {AAAI},
	Title = {Taxonomy Completion via Triplet Matching Network},
	Year = {2021}
}

@inproceedings{10.1145/3485447.3512002,
author = {Lee, Dongha and Shen, Jiaming and Kang, Seongku and Yoon, Susik and Han, Jiawei and Yu, Hwanjo},
title = {TaxoCom: Topic Taxonomy Completion with Hierarchical Discovery of Novel Topic Clusters},
year = {2022},
isbn = {9781450390965},
publisher = {Association for Computing Machinery},
address = {New York, NY, USA},
url = {https://doi.org/10.1145/3485447.3512002},
doi = {10.1145/3485447.3512002},
booktitle = {Proceedings of the ACM Web Conference 2022},
pages = {2819–2829},
numpages = {11},
location = {Virtual Event, Lyon, France},
series = {WWW '22}
}

@inproceedings{10.1145/3394486.3403244,
author = {Huang, Jiaxin and Xie, Yiqing and Meng, Yu and Zhang, Yunyi and Han, Jiawei},
title = {CoRel: Seed-Guided Topical Taxonomy Construction by Concept Learning and Relation Transferring},
year = {2020},
isbn = {9781450379984},
publisher = {Association for Computing Machinery},
address = {New York, NY, USA},
url = {https://doi.org/10.1145/3394486.3403244},
doi = {10.1145/3394486.3403244},
booktitle = {Proceedings of the 26th ACM SIGKDD International Conference on Knowledge Discovery \& Data Mining},
pages = {1928–1936},
numpages = {9},
location = {Virtual Event, CA, USA},
series = {KDD '20}
}

@inproceedings{10.1145/3219819.3220115,
author = {Shen, Jiaming and Wu, Zeqiu and Lei, Dongming and Zhang, Chao and Ren, Xiang and Vanni, Michelle T. and Sadler, Brian M. and Han, Jiawei},
title = {HiExpan: Task-Guided Taxonomy Construction by Hierarchical Tree Expansion},
year = {2018},
isbn = {9781450355520},
publisher = {Association for Computing Machinery},
address = {New York, NY, USA},
url = {https://doi.org/10.1145/3219819.3220115},
doi = {10.1145/3219819.3220115},

booktitle = {Proceedings of the 24th ACM SIGKDD International Conference on Knowledge Discovery \& Data Mining},
pages = {2180–2189},
numpages = {10},
location = {London, United Kingdom},
series = {KDD '18}
}

@inproceedings{takeoka-etal-2021-low,
    title = "Low-resource Taxonomy Enrichment with Pretrained Language Models",
    author = "Takeoka, Kunihiro  and
      Akimoto, Kosuke  and
      Oyamada, Masafumi",
    editor = "Moens, Marie-Francine  and
      Huang, Xuanjing  and
      Specia, Lucia  and
      Yih, Scott Wen-tau",
    booktitle = "Proceedings of the 2021 Conference on Empirical Methods in Natural Language Processing",
    month = nov,
    year = "2021",
    address = "Online and Punta Cana, Dominican Republic",
    publisher = "Association for Computational Linguistics",
    url = "https://aclanthology.org/2021.emnlp-main.217/",
    doi = "10.18653/v1/2021.emnlp-main.217",
    pages = "2747--2758",

}

@inproceedings{xue-etal-2024-insert,
    title = "Insert or Attach: Taxonomy Completion via Box Embedding",
    author = "Xue, Wei  and
      Shen, Yongliang  and
      Ren, Wenqi  and
      Guo, Jietian  and
      Pu, Shiliang  and
      Lu, Weiming",
    editor = "Ku, Lun-Wei  and
      Martins, Andre  and
      Srikumar, Vivek",
    booktitle = "Proceedings of the 62nd Annual Meeting of the Association for Computational Linguistics (Volume 1: Long Papers)",
    month = aug,
    year = "2024",
    address = "Bangkok, Thailand",
    publisher = "Association for Computational Linguistics",
    url = "https://aclanthology.org/2024.acl-long.212/",
    doi = "10.18653/v1/2024.acl-long.212",
    pages = "3851--3863",
}

@inproceedings{Mao_2020, series={KDD ’20},
   title={Octet: Online Catalog Taxonomy Enrichment with Self-Supervision},
   url={http://dx.doi.org/10.1145/3394486.3403274},
   DOI={10.1145/3394486.3403274},
   booktitle={Proceedings of the 26th ACM SIGKDD International Conference on Knowledge Discovery \&amp; Data Mining},
   publisher={ACM},
   author={Mao, Yuning and Zhao, Tong and Kan, Andrey and Zhang, Chenwei and Dong, Xin Luna and Faloutsos, Christos and Han, Jiawei},
   year={2020},
   month=Aug, pages={2247–2257},
   collection={KDD ’20} }

@inproceedings{karamanolakis-etal-2020-txtract,
    title = "{TX}tract: Taxonomy-Aware Knowledge Extraction for Thousands of Product Categories",
    author = "Karamanolakis, Giannis  and
      Ma, Jun  and
      Dong, Xin Luna",
    editor = "Jurafsky, Dan  and
      Chai, Joyce  and
      Schluter, Natalie  and
      Tetreault, Joel",
    booktitle = "Proceedings of the 58th Annual Meeting of the Association for Computational Linguistics",
    month = jul,
    year = "2020",
    address = "Online",
    publisher = "Association for Computational Linguistics",
    url = "https://aclanthology.org/2020.acl-main.751/",
    doi = "10.18653/v1/2020.acl-main.751",
    pages = "8489--8502",

}

@inproceedings{10.1145/1031171.1031252,
author = {Ziegler, Cai-Nicolas and Lausen, Georg and Schmidt-Thieme, Lars},
title = {Taxonomy-driven computation of product recommendations},
year = {2004},
isbn = {1581138741},
publisher = {Association for Computing Machinery},
address = {New York, NY, USA},
url = {https://doi.org/10.1145/1031171.1031252},
doi = {10.1145/1031171.1031252},
booktitle = {Proceedings of the Thirteenth ACM International Conference on Information and Knowledge Management},
pages = {406–415},
numpages = {10},
location = {Washington, D.C., USA},
series = {CIKM '04}
}

@ARTICLE{2021ITKDE..33.2505P,
       author = {{Peng}, Hao and {Li}, Jianxin and {Wang}, Senzhang and {Wang}, Lihong and {Gong}, Qiran and {Yang}, Renyu and {Li}, Bo and {Yu}, Philip S. and {He}, Lifang},
        title = "{Hierarchical Taxonomy-Aware and Attentional Graph Capsule RCNNs for Large-Scale Multi-Label Text Classification}",
      journal = {IEEE Transactions on Knowledge and Data Engineering},
         year = 2021,
        month = jan,
       volume = {33},
       number = {6},
        pages = {2505-2519},
          doi = {10.1109/TKDE.2019.2959991},
       adsurl = {https://ui.adsabs.harvard.edu/abs/2021ITKDE..33.2505P}
}

@inbook{inbook,
author = {Gonçalves, Rafael and Horridge, Matthew and Li, Rui and Liu, Yu and Musen, Mark and Nyulas, Csongor and Obamos, Evelyn and Shrouty, Dhananjay and Temple, David},
year = {2019},
month = {10},
pages = {418-435},
title = {Use of OWL and Semantic Web Technologies at Pinterest},
isbn = {978-3-030-30795-0},
doi = {10.1007/978-3-030-30796-7_26}
}

@article{journals/coling/VelardiFN13,
  author = {Velardi, Paola and Faralli, Stefano and Navigli, Roberto},
  ee = {http://dx.doi.org/10.1162/COLI_a_00146},
  journal = {Computational Linguistics},
  number = 3,
  pages = {665-707},
  title = {OntoLearn Reloaded: A Graph-Based Algorithm for Taxonomy Induction.},
  url = {http://dblp.uni-trier.de/db/journals/coling/coling39.html#VelardiFN13},
  volume = 39,
  year = 2013
}

@misc{ma2021hyperexpantaxonomyexpansionhyperbolic,
      title={HyperExpan: Taxonomy Expansion with Hyperbolic Representation Learning}, 
      author={Mingyu Derek Ma and Muhao Chen and Te-Lin Wu and Nanyun Peng},
      year={2021},
      eprint={2109.10500},
      archivePrefix={arXiv},
      primaryClass={cs.CL},
      url={https://arxiv.org/abs/2109.10500}, 
}

@misc{ganea2018hyperbolicentailmentconeslearning,
      title={Hyperbolic Entailment Cones for Learning Hierarchical Embeddings}, 
      author={Octavian-Eugen Ganea and Gary Bécigneul and Thomas Hofmann},
      year={2018},
      eprint={1804.01882},
      archivePrefix={arXiv},
      primaryClass={cs.LG},
      url={https://arxiv.org/abs/1804.01882}, 
}

@article{ROCHBERG20191622,
title = {Complex hyperbolic geometry and Hilbert spaces with complete Pick kernels},
journal = {Journal of Functional Analysis},
volume = {276},
number = {5},
pages = {1622-1679},
year = {2019},
issn = {0022-1236},
doi = {https://doi.org/10.1016/j.jfa.2018.08.017},
url = {https://www.sciencedirect.com/science/article/pii/S0022123618303197},
author = {Richard Rochberg}
}

@misc{rusak2025infonceidentifyinggaptheory,
      title={InfoNCE: Identifying the Gap Between Theory and Practice}, 
      author={Evgenia Rusak and Patrik Reizinger and Attila Juhos and Oliver Bringmann and Roland S. Zimmermann and Wieland Brendel},
      year={2025},
      eprint={2407.00143},
      archivePrefix={arXiv},
      primaryClass={cs.LG},
      url={https://arxiv.org/abs/2407.00143}, 
}

@article{Rahman_2022,
doi = {10.1088/1612-202X/ac5040},
url = {https://doi.org/10.1088/1612-202X/ac5040},
year = {2022},
month = {feb},
publisher = {IOP Publishing},
volume = {19},
number = {3},
pages = {035204},
author = {Rahman, Atta Ur and Haddadi, Saeed and Reza Pourkarimi, Mohammad and Ghominejad, Mehrdad},
title = {Fidelity of quantum states in a correlated dephasing channel},
journal = {Laser Physics Letters},
}
\end{document}